\documentclass[10pt,twocolumn,letterpaper]{article}

\usepackage[pagenumbers]{cvpr} 

\definecolor{cvprblue}{rgb}{0.21,0.49,0.74}

\definecolor{promptblue}{HTML}{2B6CB0}
\definecolor{promptbackground}{HTML}{EDF5FC}
\usepackage[pagebackref,breaklinks,colorlinks,allcolors=cvprblue]{hyperref}

\usepackage{xcolor}
\usepackage{soul}
\sethlcolor{yellow}

\usepackage{enumitem}
\usepackage{graphicx}

\usepackage{booktabs}
\usepackage{amssymb}
\usepackage{colortbl}

\usepackage{tabularx}

\usepackage{caption}
\usepackage{multirow}
\usepackage{adjustbox}

\usepackage{array,makecell}
\usepackage[table]{xcolor}

\def\confName{CVPR}
\def\confYear{2027}

\title{Video2Commentary-Bench: Can MLLMs Generate Clue-Grounded Commentary from Streaming Sports Videos?}

\author{%
  {\normalsize
    Lidong Zou\textsuperscript{1}\enspace
    Lidong Lu\textsuperscript{1}\enspace
    Jiaxin Lv\textsuperscript{1}\enspace
    Xinyi Mao\textsuperscript{1}\enspace
    Liangrui Dong\textsuperscript{1}\enspace
    Zhenquan Li\textsuperscript{1}\enspace
    Tong Lu\textsuperscript{1}\thanks{Corresponding author.}\enspace
    Guo Chen\textsuperscript{2}%
  }\\[0.5em]
  \textsuperscript{1}Nanjing University\qquad
  \textsuperscript{2}NVIDIA\\[0.5em]
  {\small\url{https://video2commentary-bench.github.io/}}
}

\makeatletter
\g@addto@macro\@maketitle{%
  \noindent\begin{minipage}{\textwidth}
    \centering
    \includegraphics[width=\textwidth]{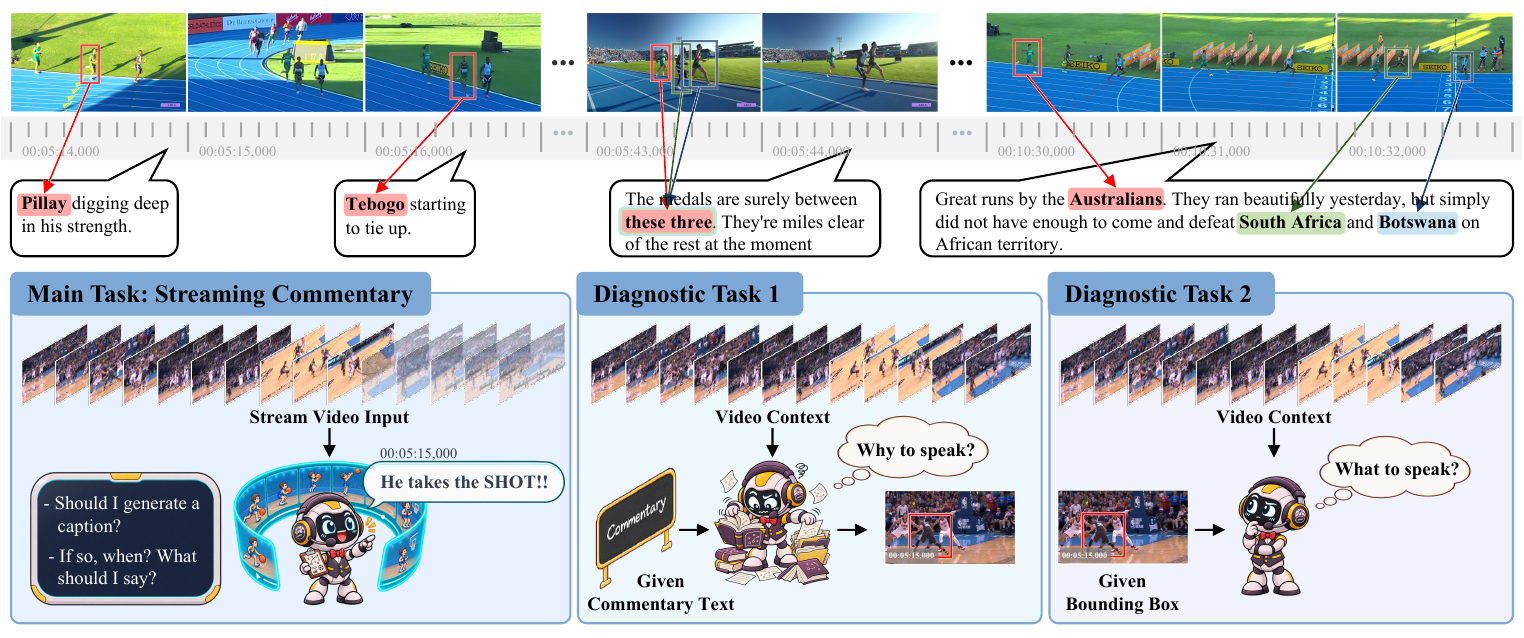}
    \captionof{figure}{\textbf{Overview of Video2Commentary-Bench.}
      \textit{Top:} Examples of commentary linked to timestamped visual clues.
      \textit{Bottom:} The main task evaluates autonomous streaming commentary
      generation, while two complementary diagnostic tasks isolate its
      underlying capabilities: grounding commentary in spatiotemporal
      evidence and generating commentary from specified visual evidence.}
    \label{fig:figure_1}
  \end{minipage}\par
  \vspace{0.8em}
}
\makeatother

\begin{document}
\maketitle


\begin{abstract}
Reliable streaming sports commentary requires models to decide whether, when, and what to say based on visual evidence available at each moment. However, existing benchmarks provide limited joint evaluation of these capabilities. We introduce Video2Commentary-Bench, a clue-grounded benchmark for streaming sports commentary, comprising 81 sports videos totaling 932.5 minutes. Each video preserves a complete, temporally continuous competition segment with contextual information. The benchmark contains 3,254 timestamped commentary segments, of which 2,680 are linked to 6,011 visual clue boxes. To assess different aspects of this task, we design one main task for causal streaming commentary generation and two diagnostic tasks for commentary-to-spatiotemporal grounding and box-conditioned commentary generation. We evaluate 11 representative open-source and closed-source multimodal large language models. Results reveal substantial limitations in both visual evidence localization and factually reliable commentary generation: the best joint spatiotemporal grounding score reaches only 27.48\%, while factual accuracy peaks at just 11.88\%, even when explicit visual clues are provided. These findings highlight the challenges of generating timely, visually grounded, and factually reliable sports commentary, and we hope Video2Commentary-Bench will facilitate further research in this direction.
\end{abstract}    
\section{Introduction}
\label{sec:intro}

Sports commentary is more than describing the actions visible in a video, requiring models to understand how the competition unfolds. Recent advances in multimodal large language models (MLLMs) have substantially improved video understanding, particularly in event recognition and spatiotemporal reasoning, providing a promising foundation for these capabilities. However, translating general video understanding into effective sports commentary remains challenging, as it requires coordinated decisions about what to comment on, when to comment, and how to ground the commentary in visual clue.

Research on sports commentary has advanced along complementary directions. Benchmarks for commentary generation and temporal alignment assess what models say and how their descriptions correspond to video events \cite{qi2023goal, zhang2024descriptive, mkhallati2023soccernet, rao2024matchtime, ge2024scbench, zheng2026gamecommbench}, but provide limited assessment of commentary decisions under causal streaming constraints. Streaming benchmarks further examine online generation, response timing, and factual reliability \cite{chen2025live, xu2026streamingvlm, wang2026boxcomm, wu2026nba_streaming, gao2026dircast}, yet give less attention to explicit evidence localization and generation guided by specified visual regions. Related benchmarks also assess visual grounding and fine-grained spatial reasoning in sports \cite{elsharkawi2026soccerlens, yang2026stepping}, but their connection to causal decisions about what and when to comment remains less explored. Despite these advances, few work has jointly evaluated causal commentary decisions, spatiotemporal evidence localization, and factually consistent generation conditioned on explicit visual regions in a multi-sport setting.

We introduce Video2Commentary-Bench, illustrated in Figure~\ref{fig:figure_1}, a clue-grounded benchmark for streaming sports video commentary. Video2Commentary-Bench contains 15.54 hours continuous competition footage across 9 sports categories and 32 subcategories. It includes 3,254 commentary segments, of which 2,680 have detailed visual clue annotations. By preserving competition context beyond isolated highlights, the benchmark supports joint evaluation of visual grounding, causal decision-making, and conditioned generation.

Video2Commentary-Bench comprises one main task and two complementary diagnostic tasks. The main task, \textit{causal streaming commentary generation}, evaluates the complete commentary generation process, requiring models to autonomously decide whether, when, and what to comment on using only observed video frames. This process relies on both identifying relevant visual evidence and translating it into accurate commentary. To disentangle these capabilities, the two diagnostic tasks examine the commentary--evidence relationship from opposite directions. \textit{Commentary-to-spatiotemporal grounding} starts from a given commentary and requires models to localize its supporting visual evidence in time and space, while \textit{box-conditioned commentary generation} provides explicit visual evidence through target bounding boxes and evaluates whether models can generate corresponding commentary. Together, these tasks assess overall streaming commentary capability and its underlying grounding and generation abilities.

We evaluate 11 representative open-source and closed-source MLLMs on Video2Commentary-Bench. On the main task, GPT-6.1-Sol \cite{openai2026gpt61sol} and Gemini-4 Argon \cite{google2026gemini4argon} achieve Causal-Weighted F1 scores of 11.50\% and 12.22\%, respectively, outperforming the strongest open-source model, Qwen3.5-27B \cite{qwen3.5}. Despite this advantage, overall performance remains limited. The diagnostic results further reveal challenges underlying this limitation: models struggle to localize supporting visual evidence, with the best P-STIoU reaching only 27.48\%, and to generate factually accurate descriptions even when visual targets are explicitly provided, with the highest factual accuracy reaching only 11.88\%. These findings indicate that reliable streaming commentary requires improvements not only in autonomous event selection, but also in visual grounding and evidence-based content generation.

\section{Related Work}

\providecommand{\benchyes}{\ensuremath{\checkmark}}
\providecommand{\benchno}{\ensuremath{\times}}
\definecolor{benchblue}{RGB}{230,240,252}

\begin{table*}[t]
\centering
\caption{\textbf{Comparison of benchmarks across key aspects}: number of sports (\#Sport), number of videos (\#Videos), average video duration in seconds (Avg.Dur.), total video duration in hours (Total Dur.), number of spatiotemporal evidence annotations (\#ST Evid), annotation method (M/A for manual/automatic and A\&M for both), temporal grounding (TG), spatial grounding (SG), multi-object grounding (MO), and visual-cue-guided generation (VCG).}
\label{tab:benchmark_comparison}
\small
\setlength{\tabcolsep}{3.2pt}
\renewcommand{\arraystretch}{1.0}
\begin{adjustbox}{max width=\textwidth}
\begin{tabular}{lrrrrrccccc}
\toprule
\textbf{Benchmark} & \textbf{\#Sport} & \textbf{\#Videos} & \textbf{Avg.Dur(s)} & \textbf{Total Dur.(h)} & \textbf{\#ST Evid} & \textbf{Anno.} & \textbf{TG} & \textbf{SG} & \textbf{MO} & \textbf{VCG} \\
\midrule
\multicolumn{11}{l}{\textit{Clue-grounded Video QA}} \\
TVQA+ \cite{lei2020tvqa+} & -- & 4,198 & 61.49 & 71.70 & 340,209 & M & \benchyes & \benchyes & \benchyes & \benchno \\
NExT-GQA \cite{xiao2024can} & -- & 1,557 & 40.48 & 17.51 & 10,531 & M & \benchyes & \benchno & \benchno & \benchno \\
ReXTime \cite{chen2024rextime} & -- & 8,106 & 119.70 & 269.52 & 12,759 & A\&M & \benchyes & \benchno & \benchno & \benchno \\
CG-Bench \citep{chen2025cg} & -- & 1,219 & 1,624.40 & 550.00 & 14,362 & M & \benchyes & \benchno & \benchno & \benchno \\
\midrule
\multicolumn{11}{l}{\textit{Sports Video Understanding}} \\
FineGym \cite{shao2020finegym} & 1 & 303 & 8,411.88 & 708.00 & 32,697 & M & \benchno & \benchno & \benchno & \benchno \\
MultiSports \cite{li2021multisports} & 4 & 3,200 & 20.90 & 18.58 & 902,000 & M & \benchno & \benchno & \benchno & \benchno \\
SportsMOT \cite{cui2023sportsmot} & 3 & 240 & 25.06 & 1.67 & 1,629,490 & M & \benchno & \benchno & \benchno & \benchno \\
SPORTU \citep{xia2025sportu} & 7 & 1,701 & -- & -- & 0 & M & \benchno & \benchno & \benchno & \benchno \\
\midrule
\multicolumn{11}{l}{\textit{Sports Commentary}} \\
GOAL \cite{qi2023goal} & 1 & 8,900 & 10.31 & 25.50 & 0 & M & \benchno & \benchno & \benchno & \benchno \\
BH-Commentary \cite{zhang2024descriptive} & 1 & 4,396 & 8.27 & 10.10 & 0 & -- & \benchno & \benchno & \benchno & \benchno \\
SoccerNet-Caption \cite{mkhallati2023soccernet} & 1 & 942 & 2,735.92 & 715.90 & 0 & M & \benchno & \benchno & \benchno & \benchno \\
SCBench\textsubscript{CommentarySet} \cite{ge2024scbench} & 6 & 5,775 & 14.50 & 23.26 & 0 & M & \benchno & \benchno & \benchno & \benchno \\
BoxComm \cite{wang2026boxcomm} & 1 & 445 & 629.39 & 77.80 & 0 & A & \benchno & \benchno & \benchno & \benchno \\
NBA\_Streaming \cite{wu2026nba_streaming} & 1 & 152 & 7,282.89 & 307.50 & 35,000 & M & \benchno & \benchno & \benchno & \benchno \\
DirCast \cite{gao2026dircast} & 1 & 2,912 & 36.00 & 15.20 & 0 & A & \benchno & \benchno & \benchno & \benchno \\
\midrule
\rowcolor{benchblue}
\textbf{Video2Commentary-Bench} & 9 & 81 & 691.00 & 15.54 & 6,011 & M & \benchyes & \benchyes & \benchyes & \benchyes \\
\bottomrule
\end{tabular}%
\end{adjustbox}
\end{table*}

\paragraph{Clue-Grounded Video Benchmarks.}
Clue-grounded video benchmarks evaluate whether model predictions are supported by localized visual evidence. TVQA+ \cite{lei2020tvqa+} links questions and answers to object-level bounding boxes, while NExT-GQA \cite{xiao2024can} adds temporal evidence annotations to video question answering. ReXTime \cite{chen2024rextime} examines cross-temporal reasoning, and CG-Bench \cite{chen2025cg} extends clue-grounded evaluation to long videos through question--answer--clue triplets and explicit evidence localization. While these benchmarks establish evidence grounding primarily in question answering, we extend it to open-ended commentary, evaluating both visual evidence localization from commentary and commentary generation conditioned on explicit visual regions.

\paragraph{Sports Video Understanding.}
Sports video understanding encompasses fine-grained action recognition, event localization, and performance assessment. FineGym \cite{shao2020finegym} provides hierarchical annotations at action and sub-action levels, while E2E-Spot \cite{hong2022spotting} addresses temporally precise event spotting by combining global context with frame-level appearance and motion changes. FineDiving \cite{xu2022finediving} introduces fine-grained action-procedure annotations for interpretable performance assessment. Beyond recognition and localization, Sports-QA \cite{li2026sports} investigates temporal, causal, and counterfactual reasoning through video question answering, while MatchVision \cite{rao2025towards} learns spatiotemporal representations for soccer action classification, commentary generation, and foul recognition. These works advance sports event understanding, but do not jointly evaluate autonomous commentary decisions and object-level visual grounding in continuous videos. Video2Commentary-Bench connects these capabilities through evidence-grounded streaming commentary evaluation.

\paragraph{Sports Commentary Benchmarks.}
Sports commentary benchmarks have evolved from generation over pre-segmented clips toward temporal alignment and continuous streaming. GOAL \cite{qi2023goal} studies knowledge-grounded soccer commentary, while BH-Commentary \cite{zhang2024descriptive} targets basketball highlights. SoccerNet-Caption \cite{mkhallati2023soccernet} introduces temporally anchored commentary for untrimmed broadcasts, and MatchTime \cite{rao2024matchtime} improves video--commentary alignment. SCBench \cite{ge2024scbench} extends evaluation to multiple sports through its six-dimensional SCORES framework. More specialized benchmarks investigate expert tennis analysis with TennisVL \cite{liu2026tennisexpert} and category-conditioned commentary in boxing with BoxComm \cite{wang2026boxcomm}. Streaming-oriented studies further advance this direction. LiveSports-3K \cite{chen2025live} introduces a Closed Captions track with 1,702 events, evaluating real-time commentary generation aligned with reference ASR transcripts, while Inf-Streams-Eval \cite{xu2510streamingvlm} examines continuous narration over long videos. NBA\_Streaming \cite{wu2026nba_streaming} provides a particularly relevant benchmark for causal streaming commentary, jointly evaluating event localization, response reliability, factual grounding, and commentary quality in continuous basketball videos. GameCommBench \cite{zheng2026gamecommbench} further broadens commentary evaluation across board games, sports, and esports through its Type-Aware Commentary Evaluation (TACE), distinguishing different functional types of commentary. DirCast \cite{gao2026dircast} explores causal real-time commentary jointly with camera selection in esports. These works make substantial progress in streaming generation, cross-domain evaluation, and commentary quality assessment. Complementarily, Video2Commentary-Bench focuses on object-level visual evidence and brings three capabilities into a unified multi-sport benchmark: autonomous causal commentary generation, commentary-to-spatiotemporal grounding, and box-conditioned commentary generation. This design enables separate evaluation of when to comment, where the supporting evidence occurs, and whether specified visual evidence can be translated into factually accurate commentary.

Table~\ref{tab:benchmark_comparison} compares Video2Commentary-Bench with existing sports video understanding, clue-grounded video, and sports commentary benchmarks in terms of temporal and spatial grounding, multi-object evidence, streaming commentary, and explicit visual-clue conditioning. Rather than focusing on a single aspect of commentary generation, Video2Commentary-Bench jointly evaluates the overall streaming task and its underlying evidence localization and generation capabilities.
\section{Video2Commentary-Bench}

\subsection{Dataset Construction}
We construct Video2Commentary-Bench in three stages: video collection, fine-grained alignment of commentary with visual clue and iterative human review. We describe each stage below.

\begin{figure*}[t]
    \centering

    \begin{subfigure}[t]{0.32\textwidth}
        \centering
        \includegraphics[width=\linewidth]{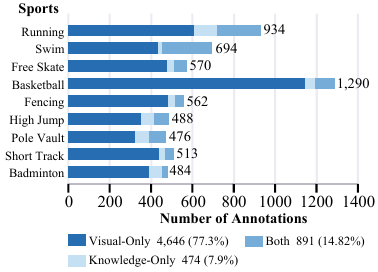}
        \caption{Distribution of annotation types across sports.}
        \label{fig:subfig1}
    \end{subfigure}\hfill
    \begin{subfigure}[t]{0.32\textwidth}
        \centering
        \includegraphics[width=\linewidth]{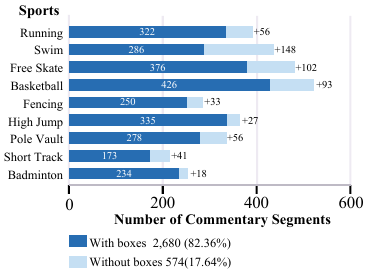}
        \caption{Distribution of commentary segments across sports.}
        \label{fig:subfig2}
    \end{subfigure}\hfill
    \begin{subfigure}[t]{0.32\textwidth}
        \centering
        \includegraphics[width=\linewidth]{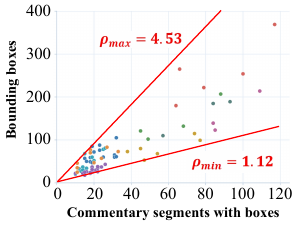}
        \caption{Relationship between boxed commentary segments and bounding boxes per video.}
        \label{fig:subfig3}
    \end{subfigure}
    
    \par\medskip

    \begin{subfigure}[t]{0.32\textwidth}
        \centering
        \includegraphics[width=\linewidth]{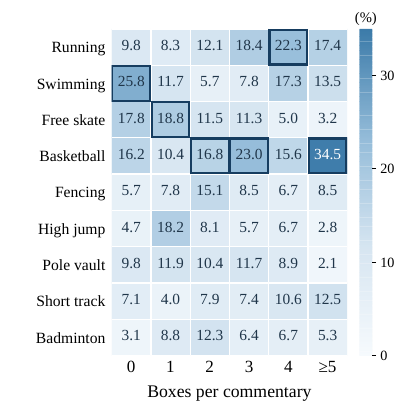}
        \caption{Distribution of commentary segments by sport and number of annotated bounding boxes.}
        \label{fig:subfig4}
    \end{subfigure}\hfill
    \begin{subfigure}[t]{0.32\textwidth}
        \centering
        \includegraphics[width=\linewidth]{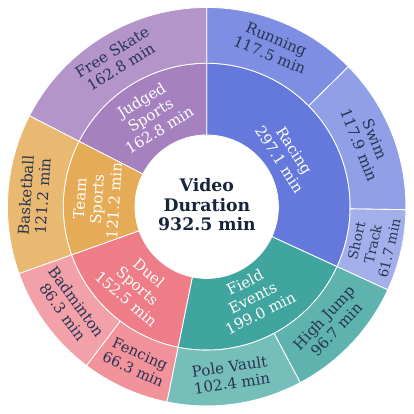}
        \caption{Distribution of video duration across sports. The inner and outer rings represent broad sports categories and individual sports respectively.}
        \label{fig:subfig5}
    \end{subfigure}\hfill
    \begin{subfigure}[t]{0.32\textwidth}
        \centering
        \includegraphics[width=\linewidth]{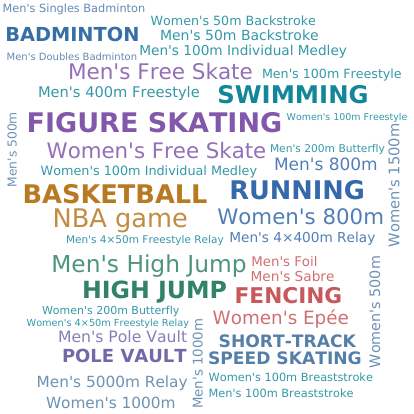}
        \caption{Word cloud of sports and events, showing the variety of Video2Commentary-Bench.}
        \label{fig:subfig6}
    \end{subfigure}

    \caption{\textbf{Overview of dataset statistics across sports.} The benchmark spans diverse sports and links commentary to explicit visual clue, while retaining segments without bounding-box annotations to preserve the continuity and context of the original commentary.}
    \label{fig:dataset_statistics}
\end{figure*}

To preserve the progression and context of sports competitions, we collect publicly available videos primarily from official event channels and sports broadcasters. Each video covers a complete, temporally continuous competition segment, such as an entire quarter, race, bout or event stage, rather than an isolated highlight. We prioritize clear footage, intelligible commentary, and identifiable participants, retaining the original audio. 

 We annotate commentary and visual clue correspondence in two stages. First, an automatic speech recognition (ASR) model transcribes the commentary audio. Annotators verify the transcripts against the original audio, correct athlete names and sport-specific terms, and group the verified text into coherent commentary segments. Second, they identify visual cues referred to by each segment, including athletes, referee actions, and on-screen scoreboards, and annotate their times and bounding boxes. For streaming evaluation, annotations generally rely on footage available no later than the commentary. Commentary without directly identifiable visual cues is retained without forced visual alignment.

 The review covers three aspects: (1) \textit{record integrity}: checking for missing fields and inconsistent timestamps; (2) \textit{visual support}: verifying that cue descriptions match the annotated regions and can be confirmed in the video; (3) \textit{temporal validity}, checking whether streaming annotations rely on future frames or confuse broadcast replays with live action. Revised records are reviewed again, while unresolved visual links are excluded from the grounded subset.

\subsection{Dataset Statistics}

Video2Commentary-Bench contains 81 videos totaling 15.54 hours, each covering a complete and temporally continuous competition segment. The dataset spans 9 major sports categories and 32 subcategories, covering diverse competition formats, including races, field events, head-to-head contests, team competitions, and judged performances, as illustrated in Figure~\ref{fig:subfig5} and Figure~\ref{fig:subfig6}. As detailed in Table~\ref{tab:benchmark_comparison}, each video has an average duration of 691 seconds, providing sufficient temporal context for capturing event development and participant interactions while keeping video processing manageable.

The dataset contains 3,254 timestamped commentary segments, of which 2,680 (82.36\%) are associated with 6,011 bounding boxes covering athletes, officials, scoreboards, and other visual cues relevant to the commentary. These object-level annotations establish explicit visual references for commentary, enabling the evaluation of whether generated descriptions are grounded in specific participants, objects, and scene elements. The annotation complexity varies across videos, with the average number of boxes per grounded commentary segment ranging from approximately 1.1 to 4.5. Moreover, the distribution of visual clues differs across sports, as shown in Figure~\ref{fig:subfig3} and Figure~\ref{fig:subfig4}. These variations provide diverse evidence-association scenarios for evaluating visual grounding and commentary generation across different sports.

\subsection{Evaluation}

We organize the evaluation into one main task and two complementary diagnostic tasks. The main task, \textbf{causal streaming commentary generation}, evaluates models' ability to autonomously decide when to comment and generate appropriate content from observed video frames. The two diagnostic tasks further examine the underlying capabilities: \textbf{commentary-to-spatiotemporal grounding} evaluates whether models can localize visual evidence supporting a given commentary, while \textbf{box-conditioned commentary generation} assesses their ability to generate grounded commentary from specified visual evidence. Together, these tasks provide a comprehensive assessment of commentary decision-making, visual grounding, and content generation.

\subsubsection{Evaluation Tasks}

\paragraph{Task 1: Causal Streaming Commentary Generation (Main Task).}
This task evaluates whether models can autonomously determine when to comment and what to say in continuous sports videos. Models receive video frames sampled at 1 FPS in chronological order, their original timestamps, and previously generated commentaries as historical context. Based only on the frames observed so far, they produce zero or more timestamped commentary segments, each consisting of a predicted trigger time and commentary text, denoted by $P=\{(\hat{t}_i,\hat{c}_i)\}_{i=1}^{N_p}$. Unlike conventional video captioning, this task requires incremental commentary decisions rather than generating descriptions for predefined video segments.

\paragraph{Task 2: Commentary-to-Spatiotemporal Grounding (Diagnostic Task).}
This task examines whether models can identify the visual evidence underlying a given commentary description. Each sample provides the competition name, surrounding commentary context, and video frames sampled at 1 FPS with their original-video timestamps. Given a target description $d$, the model predicts one or more timestamp--bounding-box pairs, $P_d=\{(\hat{t}_i,\hat{B}_i)\}$. Ground-truth boxes outside the evaluated segment are excluded, and descriptions without remaining annotations are discarded. Since our annotations mark representative frames at which relevant actions begin rather than continuously tracking objects, this task focuses on point-based spatiotemporal localization.

\paragraph{Task 3: Box-conditioned Commentary Generation (Diagnostic Task).}
This task evaluates whether models can generate accurate and contextually appropriate commentary from specified visual evidence. The model receives chronologically ordered video frames, target bounding boxes, and preceding commentary as context, and generates commentary describing the specified visual content. Neither reference commentary nor textual descriptions of the target clues are provided. By explicitly specifying the visual evidence, this task removes the need for autonomous event selection and triggering, allowing us to focus on whether models can correctly interpret visual entities and actions and convey their competitive significance in natural commentary.

\subsubsection{Evaluation Metrics}

We evaluate model performance progressively, from commentary triggering and content quality to causal consistency and spatiotemporal grounding. The detailed evaluation criteria and implementation protocols are provided in the supplementary material.

\paragraph{Commentary Triggering.}
We match predicted and reference commentaries one-to-one based on their trigger times, allowing a maximum temporal difference of $2.0\,\mathrm{s}$. Matching first maximizes the number of valid pairs and then minimizes their total temporal error. We report \textbf{Trigger F1 (Trig.F1)}, computed from the number of matched pairs relative to the total numbers of predictions and references. Unmatched predictions and references are treated as false positives and false negatives, respectively.

\paragraph{Commentary Quality.}
We use GPT-6.1 Sol \cite{openai2026gpt61sol} as an LLM judge to assess generated commentary against reference commentary, preceding model-generated commentary, and annotated visual evidence. The rubric contains ten weighted criteria covering event, entity, action, outcome, contextual consistency, relevance, informativeness, factuality, non-redundancy, and clarity, together with separately weighted visual-evidence items. Each criterion is judged as \texttt{MET}, \texttt{UNMET}, or \texttt{NA}, with inapplicable criteria excluded from scoring. We calculate a normalized weighted score for each commentary. The average score over matched commentary pairs is reported as the \textbf{Content Score (Cont.)}, while the average over all generated samples is reported as the \textbf{Rubric Score}. We further report \textbf{Visual Evidence (Vis.Evid.)}, \textbf{Core Event (Core Ev.)}, and \textbf{Factual Accuracy (Fact.Acc.)}, calculated as the proportions of \texttt{MET} judgments among applicable judgments for their respective criteria.

\paragraph{Causal Consistency.}
We further examine whether correctly expressed visual evidence is temporally consistent with the predicted trigger time. An evidence item is considered causally valid if its earliest annotated occurrence is no later than $1.0\,\mathrm{s}$ after the predicted trigger. \textbf{Caus.} reports the proportion of causally valid items among all assessable evidence items across matched commentaries. Commentaries without assessable visual clues are excluded from this statistic and assigned a neutral causal factor of $1$ only in joint evaluation, as they are not subject to a specific visual-clue timing constraint.

\paragraph{Joint Evaluation.}
We report \textbf{Causal-Weighted F1 (CW-F1)} to jointly evaluate triggering, commentary quality, and causal consistency. For each matched prediction, its quality score is multiplied by its causal score. These products are summed and normalized by the total number of predictions and references, with a factor of two, thereby accounting for content quality, causal validity, missed commentaries, and redundant predictions.

\paragraph{Spatiotemporal Grounding.}
We evaluate visual-evidence localization by matching predicted and ground-truth timestamp--bounding-box pairs one-to-one. Matching first maximizes the number of pairs within a $2.0\,\mathrm{s}$ temporal tolerance and then maximizes their spatial IoU. We report \textbf{Acc@2s}, the number of valid temporal matches normalized by the total localization count, and \textbf{P-STIoU@2s}, the summed IoU of valid matched pairs normalized by the same count. The normalization accounts for both missing ground-truth boxes and extra predictions, assigning no credit to unmatched pairs. Since our annotations mark representative frames rather than continuous object trajectories, we adopt point-based spatiotemporal evaluation.

\section{Experiments}
\subsection{Evaluation Settings}
\begin{table*}[t]
    \centering
    \caption{\textbf{Benchmark Results.} Performance of 11 open- and closed-source MLLMs across the main and two diagnostic tasks of Video2Commentary-Bench.}
    \label{tab:benchmark_results}
    \begingroup
    \setlength{\tabcolsep}{5.5pt}
    \renewcommand{\arraystretch}{1.0}
    \small
    \resizebox{\textwidth}{!}{%
    \begin{tabular}{l*{10}{c}}
        \toprule
        \multirow{2}{*}{Models}
        & \multicolumn{4}{c}{Main Task}
        & \multicolumn{2}{c}{Diagnostic Task 1}
        & \multicolumn{4}{c}{Diagnostic Task 2} \\
        \cmidrule(lr){2-5}
        \cmidrule(lr){6-7}
        \cmidrule(lr){8-11}
        & Trig.F1
        & Cont.
        & Caus.
        & CW-F1
        & Acc@2s
        & P-STIoU@2s
        & Rubric Score
        & Vis.Evid.
        & Core Ev.
        & Fact.Acc. \\
        \midrule
        \multicolumn{11}{l}{\textbf{Open-source MLLMs}} \\
        \midrule
        Qwen3.8-27B \cite{qwen38}
        & 31.21 & 31.66 & 50.75 & 8.73
        & \textbf{29.93} & \textbf{7.94}
        & \textbf{30.01} & \textbf{18.85} & \textbf{28.42} & 5.49 \\
        Qwen3.5-9B \cite{qwen3.5}
        & 29.15 & 26.64 & 54.36 & 7.11
        & 24.95 & 2.98
        & 25.71 & 14.92 & 23.05 & 2.73 \\
        Qwen3.5-35B-A3B \cite{qwen3.5}
        & 30.43 & \textbf{32.77} & \textbf{55.10} & 8.75
        & 26.42 & 5.22
        & 26.87 & 15.37 & 24.02 & 3.11 \\
        Qwen3.5-27B \cite{qwen3.5}
        & \textbf{31.25} & 32.42 & 53.85 & \textbf{8.94}
        & 26.62 & 7.66
        & 28.83 & 17.20 & 26.75 & 4.62 \\
        InternVL3.5-30B-A3B\cite{wang2025internvl3_5}
        & 30.09 & 27.78 & 51.10 & 7.39
        & 11.17 & 0.36
        & 23.42 & 11.88 & 19.14 & 2.81 \\
        InternVL3.5-14B\cite{wang2025internvl3_5}
        & 26.99 & 25.45 & 44.94 & 6.20
        & 5.61 & 0.32
        & 19.74 & 8.53 & 12.57 & 1.84 \\
        GLM-4.6V-Flash \cite{vteam2025glm45vglm41vthinkingversatilemultimodal}
        & 27.75 & 25.33 & 38.71 & 6.33
        & 13.63 & 2.31
        & 20.91 & 8.37 & 13.25 & 3.16 \\
        Gemma4-12B \cite{gemmateam2026gemma4}
        & 31.12 & 25.42 & 53.13 & 7.28
        & 22.04 & 2.00
        & 19.95 & 7.45 & 12.00 & 3.96 \\
        Gemma4-26B-A4B \cite{gemmateam2026gemma4}
        & 29.48 & 31.13 & 50.43 & 8.36
        & 21.05 & 2.47
        & 20.42 & 7.19 & 12.02 & \textbf{5.94} \\
        \midrule
        \multicolumn{11}{l}{\textbf{Closed-source MLLMs}} \\
        \midrule
        GPT-6.1 Sol \cite{openai2026gpt61sol}
        & 29.90 & \textbf{44.34} & 55.81 & 11.50
        & 46.88 & 22.75
        & 49.77 & \textbf{46.17} & \textbf{54.47} & 2.36 \\
        Gemini-4 Argon \cite{google2026gemini4argon}
        & \textbf{32.53} & 43.46 & \textbf{57.74} & \textbf{12.22}
        & \textbf{56.32} & \textbf{27.48}
        & \textbf{52.60} & 44.47 & 53.26 & \textbf{11.88} \\
        \bottomrule
    \end{tabular}%
    }
    \endgroup

\end{table*}

We evaluate 11 representative MLLMs on Video2Commentary-Bench, including two closed-source models, GPT-6.1-Sol \cite{openai2026gpt61sol} and Gemini-4 Argon \cite{google2026gemini4argon}, and nine open-source models spanning different model families and parameter scales \cite{qwen38, qwen3.5, wang2025internvl3_5, vteam2025glm45vglm41vthinkingversatilemultimodal, gemmateam2026gemma4}. For consistent evaluation, we uniformly sample video frames at 1 FPS, extracting frames at integer-second timestamps whenever available. This sampling strategy is applied to all models.


\subsection{Main Results}

As shown in Table~\ref{tab:benchmark_results}, closed-source MLLMs generally perform better, with Gemini-4 Argon \cite{google2026gemini4argon} achieving the best results on seven of the ten metrics. Notably, it reaches 56.32\% Acc@2s and 27.48\% P-STIoU@2s on Diagnostic Task 1, demonstrating strong visual clue localization capabilities.

Among open-source models, the Qwen family \cite{qwen3.5,qwen38} shows strengths across different capabilities. Qwen3.8-27B \cite{qwen38} leads overall among open-source models on the two diagnostic tasks, demonstrating relatively strong visual clue localization and use. Qwen3.5-27B \cite{qwen3.5} surpasses GPT-6.1 Sol \cite{openai2026gpt61sol} in commentary triggering, suggesting that open-source models can compete with closed-source models in deciding whether and when to comment. However, a substantial gap remains in precise spatiotemporal grounding. The highest P-STIoU@2s among open-source models is only 7.94\%, indicating that accurately linking commentary to specific visual evidence remains challenging.

Despite their strengths in individual evaluation dimensions, current MLLMs still struggle to produce consistently reliable commentary. For example, GPT-6.1 Sol \cite{openai2026gpt61sol} achieves the highest visual evidence and core event scores, yet its factual accuracy is only 2.36\%. This discrepancy suggests that identifying relevant visual evidence and capturing core events do not necessarily ensure factual correctness. Overall, these results reveal substantial room for improvement in generating visually grounded and factually reliable commentary.

\subsection{Further Analysis}

We conduct further analyses to investigate how different information requirements and visual input configurations affect commentary generation. Specifically, we examine model performance across visual clue types and the effects of varying frame sampling rates and input resolutions.

\paragraph{Performance Across Visual Clue Types.} We categorize annotated visual clues according to the information required for commentary generation: \textbf{Visual-Only}, which relies on visual evidence; \textbf{Knowledge-Only}, which requires background knowledge once the target entity is identified; and \textbf{Both}, which requires both visual evidence and background knowledge, as illustrated in Figure~\ref{fig:subfig1}.

\begin{table}[t]
    \centering
    \caption{
    \textbf{Model performance across annotation types.} For the main task, we report UnMatched Rate (UMR) alongside four matching-based metrics grouped into three annotation types.}
    \label{tab:vkb_compare}
    \setlength{\tabcolsep}{2pt}
    \renewcommand{\arraystretch}{1.08}
    \resizebox{\columnwidth}{!}{%
    \begin{tabular}{llccccc}
        \toprule
        Models & Anno.Type & UMR & Trig.F1 & Cont. & Caus. & CW-F1 \\
        \midrule
        \multirow{3}{*}{GPT-6.1 Sol \cite{openai2026gpt61sol}}
        & Visual-Only & 59.71 & 57.27 & 45.41 & 57.52 & 21.93 \\
        \cmidrule(lr){2-7}
        & Knowledge-Only & 67.30 & 51.88 & 46.13 & 36.36 & 21.56 \\
        \cmidrule(lr){2-7}
        & Both & 67.90 & 50.56 & 46.98 & 47.62 & 21.80 \\
        \midrule
        \multirow{3}{*}{Gemini-4 Argon \cite{google2026gemini4argon}}
        & Visual-Only & 32.05 & 78.54 & 45.14 & 57.71 & 29.36\\
        \cmidrule(lr){2-7}
        & Knowledge-Only & 46.28 & 71.26 & 39.05 & 61.54 & 26.55 \\
        \cmidrule(lr){2-7}
        & Both & 49.16 & 67.46 & 48.60 & 55.26 & 30.15 \\
        \bottomrule
    \end{tabular}%
    }
\end{table}

\begin{table*}[t]
    \centering
    \caption{\textbf{Impact of frame sampling rate and input resolution.} We evaluate GPT-6.1-sol \cite{openai2026gpt61sol} under three configurations: 1 FPS at 640 px (long side), 2 FPS at 640 px (long side), and 1 FPS at 1280 px (long side).}
    \label{tab:4_sample_resolution}
    \setlength{\tabcolsep}{3pt}
    \renewcommand{\arraystretch}{1.0}
    \resizebox{\textwidth}{!}{%
    \begin{tabular}{cc*{10}{l}}
        \toprule
        \multirow{2}{*}{FPS} & \multirow{2}{*}{Res.}
        & \multicolumn{4}{c}{Main Task}
        & \multicolumn{2}{c}{Diagnostic Task 1}
        & \multicolumn{4}{c}{Diagnostic Task 2} \\
        \cmidrule(lr){3-6}
        \cmidrule(lr){7-8}
        \cmidrule(lr){9-12}
        & & Trig.F1 & Cont. & Caus. & CW-F1
        & Acc@2s & P-STIoU@2s
        & Rubric Score & Vis.Evid. & Core Ev. & Fact.Acc. \\
        \midrule
        1 & 640
        & 29.90 & 44.34 & 55.81 & 11.50
        & 46.88 & 22.75
        & 49.77 & 46.17 & 54.47 & 2.36 \\
        2 & 640
        & $29.44_{\textcolor{red}{(-0.46)}}$ & $45.35_{\textcolor{green!50!black}{(+1.01)}}$ & $55.56_{\textcolor{red}{(-0.25)}}$ & $11.53_{\textcolor{green!50!black}{(+0.03)}}$
        & $48.34_{\textcolor{green!50!black}{(+1.46)}}$ & $24.46_{\textcolor{green!50!black}{(+1.71)}}$
        & $49.58_{\textcolor{red}{(-0.19)}}$ & $45.98_{\textcolor{red}{(-0.19)}}$ & $53.74_{\textcolor{red}{(-0.73)}}$ & $2.66_{\textcolor{green!50!black}{(+0.30)}}$ \\
        1 & 1280
        & $29.67_{\textcolor{red}{(-0.23)}}$ & $45.45_{\textcolor{green!50!black}{(+1.11)}}$ & $60.55_{\textcolor{green!50!black}{(+4.74)}}$ & $11.79_{\textcolor{green!50!black}{(+0.29)}}$
        & $49.21_{\textcolor{green!50!black}{(+2.33)}}$ & $24.07_{\textcolor{green!50!black}{(+1.32)}}$
        & $50.54_{\textcolor{green!50!black}{(+0.77)}}$ & $47.40_{\textcolor{green!50!black}{(+1.23)}}$ & $55.90_{\textcolor{green!50!black}{(+1.43)}}$ & $2.29_{\textcolor{red}{(-0.07)}}$ \\
        \bottomrule
    \end{tabular}%
    }
\end{table*}

\begin{figure*}[t]
    \centering
    \begin{subfigure}[t]{0.24\textwidth}
        \centering
        \includegraphics[width=\linewidth]
            {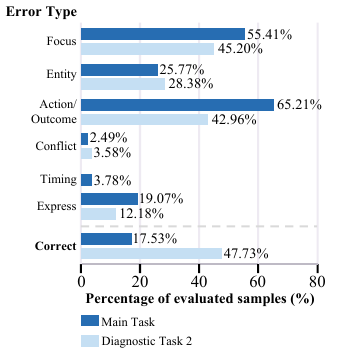}
        \caption{Error types of GPT-6.1 Sol in Main Task and Diagnostic Task 2.}
        \label{fig:8_gpt_error_type}
    \end{subfigure}\hfill
    \begin{subfigure}[t]{0.24\textwidth}
        \centering
        \includegraphics[width=\linewidth]
        {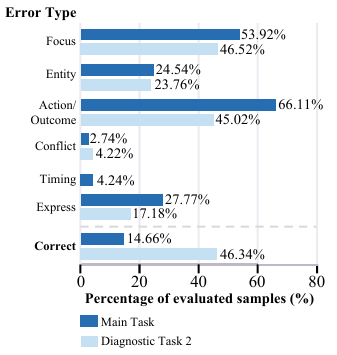}
        \caption{Error types of Gemini-4 Argon in Main Task and Diagnostic Task 2.}
        \label{fig:9_gemini_error_type}
    \end{subfigure}\hfill
    \begin{subfigure}[t]{0.24\textwidth}
        \centering
        \includegraphics[width=\linewidth]
            {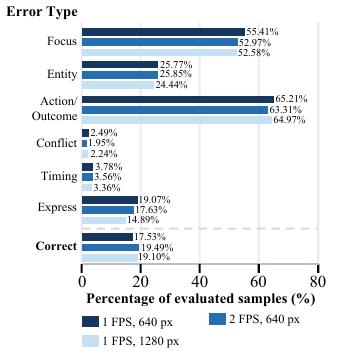}
        \caption{Error Types across three input configurations in the main task.}
        \label{fig:10_main_task_gpt_error}
    \end{subfigure}\hfill
    \begin{subfigure}[t]{0.24\textwidth}
        \centering
        \includegraphics[width=\linewidth]
            {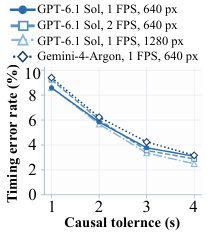}
        \caption{Evaluation results under different temporal tolerances.}
        \label{fig:time_tolerance}
    \end{subfigure}

\caption{\textbf{Commentary Quality Analysis and Temporal Sensitivity.} Comparison of commentary error distributions across models, tasks, and input configurations, together with timing error rates under different causal temporal tolerances.}
    \label{fig:error_analysis}
\end{figure*}

As shown in Table~\ref{tab:vkb_compare}, model performance varies with these information requirements, particularly in commentary coverage and quality. Gemini-4 Argon \cite{google2026gemini4argon} achieves lower unmatched rates and higher CW-F1 than GPT-6.1 Sol \cite{openai2026gpt61sol} across all three categories, although the source of its advantage differs. For Visual-Only and Knowledge-Only, Gemini does not achieve higher average causal-weighted quality among matched samples, suggesting that its advantage in CW-F1 primarily comes from broader commentary coverage. For Both, however, Gemini achieves improvements in both coverage and matched-sample quality. Notably, both models exhibit higher unmatched rates for Knowledge-Only and Both than for Visual-Only. Meanwhile, Both achieves the highest content scores among matched samples but also the highest unmatched rates. This contrast suggests that models can generate high-quality descriptions when successfully triggered, yet struggle to identify and timely comment on events requiring both visual and contextual understanding.

\paragraph{Effects of Sampling Rate and Resolution.} We further evaluate GPT-6.1 Sol \cite{openai2026gpt61sol} under different frame sampling rates and input resolutions to examine whether additional visual information consistently improves performance across the three tasks. As reported in Table~\ref{tab:4_sample_resolution}, the improvements are limited and do not necessarily translate into better commentary decisions. In particular, increasing the sampling rate to 2 FPS produces 228 additional predictions but only 16 additional temporal matches, indicating that more frequent observations encourage commentary generation without a proportional improvement in trigger accuracy. Although denser sampling provides more temporal observations and higher resolution exposes finer visual details, models still struggle to determine which observations warrant commentary and when to express them. These results suggest that improving visual input alone is insufficient to overcome the challenges of event selection and evidence-grounded commentary generation.

\paragraph{Error Type Analysis.} We classify commentary errors into six categories: focus deviation (Focus), entity errors or omissions (Entity), action/outcome errors or omissions (Action/Outcome), textual contradictions (Conflict), timing errors (Timing), and expression quality issues (Expression). Timing errors are assessed using a default tolerance of 3 seconds, and we further examine how the results vary under different temporal tolerances, as shown in Figure~\ref{fig:time_tolerance}.

The results reveal persistent difficulties in selecting relevant events and accurately describing fine-grained actions and outcomes. Providing explicit visual targets and improving input quality offer partial but uneven improvements, without fully resolving these challenges. Figures~\ref{fig:8_gpt_error_type} and \ref{fig:9_gemini_error_type} show that GPT-6.1 Sol \cite{openai2026gpt61sol} and Gemini-4 Argon \cite{google2026gemini4argon} exhibit similar error distributions in the main task. When visual targets are provided in Diagnostic Task 2, both models show substantial reductions in focus and action/outcome errors, supporting the benefit of explicit visual guidance. Nevertheless, action/outcome errors or omissions still affect approximately 43\%--45\% of samples, indicating that identifying relevant regions does not guarantee accurate interpretation of the underlying events. Figure~\ref{fig:10_main_task_gpt_error} further shows that increasing the sampling rate or resolution yields limited and category-dependent improvements in the main task. Specifically, 2 FPS input reduces action/outcome errors more substantially, whereas higher-resolution input brings greater improvements in expression quality. These results suggest that additional visual information alone is insufficient to overcome the challenges of event selection and fine-grained commentary generation.

\begin{table}[t]
    \centering
    \caption{\textbf{Agreement Between Human and Model Judgments.} Pairwise agreement between human judgments and those produced by GPT-6.1 Sol and GPT-6 Astra, as well as between the two models, measured by weighted Cohen's $\kappa$, mean absolute error (MAE), and Pearson correlation ($r$).}
    \label{tab:evaluator_agreement}
    \setlength{\tabcolsep}{4pt}
    \renewcommand{\arraystretch}{1.0}
    \resizebox{1.0\columnwidth}{!}{%
        \begin{tabular}{lccc}
            \toprule
            \textbf{Metric}
            & \shortstack{Human--6.1 Sol}
            & \shortstack{Human--6 Astra}
            & \shortstack{6.1 Sol --6 Astra} \\
            \midrule
            Weighted $\kappa$ & 0.723 & 0.685 & 0.824 \\
            MAE              & 0.128 & 0.149 & 0.079 \\
            Pearson $r$      & 0.733 & 0.686 & 0.829 \\
            \bottomrule
        \end{tabular}%
    }
\end{table}

\paragraph{Evaluation Consistency Analysis.} To assess agreement between automated and human judgments, we use stratified random sampling to select 70 matched commentaries from the main task and 30 from Diagnostic Task 2, preserving the overall proportions of Visual-Only, Knowledge-Only, and Both while controlling their relative temporal positions within videos. Two volunteers  independently evaluate the samples using the same ten criteria as the model judges. As shown in Table~\ref{tab:evaluator_agreement}, GPT-6.1 Sol and GPT-6-Astra achieve weighted $\kappa$ values of 0.723 and 0.685 against human ratings, respectively, indicating good agreement, with GPT-6.1 Sol performing slightly better across all three metrics. Agreement between the two models is higher, reaching a weighted $\kappa$ of 0.824 and suggesting consistency across model judges. However, this higher model--model agreement also highlights remaining differences between automated and human judgments. These results support the use of model judges for commentary quality evaluation.



\section{Conclusion}

In this paper, we introduced Video2Commentary-Bench, a benchmark which evaluates the challenges of streaming sports commentary through the perspectives of event selection, visual evidence understanding, and language generation. Our experiments reveal a notable gap between visual evidence recognition and reliable commentary generation: correctly identifying or covering relevant evidence does not necessarily translate into factual correctness. While explicit visual targets help reduce focus and action/outcome errors, they do not fully resolve the challenges of accurate interpretation. Moreover, increasing frame sampling rates and resolutions yields limited and inconsistent improvements, suggesting that simply providing more visual information is insufficient. Future progress requires models to better coordinate event selection, evidence interpretation, and accurate expression under streaming constraints. 

\subsection*{AI Use Statement}

Generative AI tools assisted with manuscript language editing and the development of data-processing and evaluation code. In the Main Task and Diagnostic Task 2, we used LLM judges to assess generated commentary against predefined criteria. Human annotators created and reviewed the reference commentary and visual-evidence annotations. The authors reviewed the evaluation procedures, results, and manuscript claims and take full responsibility for the work.

{
    \small
    \bibliographystyle{ieeenat_fullname}
    \bibliography{main}
}


\clearpage
\clearpage
\definecolor{inventoryblue}{RGB}{230,240,252}
\newlength{\inventorywidth}

\appendix

\twocolumn[{%
  \centering
  {\Large\bfseries Supplementary Material\par}
  \vspace{0.8em}
}]

\section{More Details in Dataset}
\raggedbottom
\makeatletter
\setlength{\@dblfptop}{0pt}
\makeatother
\subsection{Video Collection and Selection}

We primarily collect videos from sports broadcasts on YouTube, covering sports with different competition structures, action characteristics and commentary requirements. Since streaming sports commentary depends on both current footage and preceding competition context, we select complete, continuous competition units to preserve how key events unfold and the context in which they occur.

Video boundaries follow the structure of each sport rather than a fixed duration. Specifically, we retain an entire race for racing sports, one quarter or overtime period for basketball, one athlete’s complete free-skating performance, one height round for high jump and pole vault, one bout for fencing, and one game for badminton. This design provides context for identifying participants, understanding competition states and connecting successive events, while limiting lengthy content unrelated to the current competition unit. It thereby aims to reduce the influence of additional retrieval and memory demands on the evaluation of sports commentary capabilities.

Different sports also introduce distinct visual understanding and commentary requirements. Racing sports emphasize competitors’ positions, changes in ranking and finishing results; basketball, fencing and badminton involve interactions among multiple participants and rapid offensive and defensive actions; free skating requires understanding successive technical elements and their transitions; and high jump and pole vault require interpreting competition progress through attempt outcomes and preceding attempts. These differences allow the benchmark to cover varied event rhythms and visual clues, assessing whether models can select and describe events that warrant commentary within their competition context.

We manually screen videos for visual quality, audio quality and commentary content. Footage must allow major participants and key actions to be identified and support bounding-box annotation of relevant people, objects or scoreboards. Commentary must be intelligible, synchronized with the footage, and sufficiently frequent and focused on competition events to support transcription and alignment with visual evidence. We exclude duplicates, incomplete competition units, low-quality footage, videos with frequent audio interruptions or noticeable audiovisual desynchronization, and videos whose commentary largely diverges from the competition shown. \textbf{The final collection contains 81 videos spanning 9 sports, totaling approximately 15.54 hours.} We retain the original audio for subsequent transcription and manual verification. Table~\ref{tab:video_inventory} lists the competition information, competition units, durations and commentary annotation counts for all videos.

\par
\begingroup
\small
\setlength{\tabcolsep}{2.5pt}
\renewcommand{\arraystretch}{0.98}

\newlength{\inventoryColA}
\settowidth{\inventoryColA}{81}
\addtolength{\inventoryColA}{0.5em}

\newlength{\inventoryColB}
\settowidth{\inventoryColB}{Short Track}
\addtolength{\inventoryColB}{0.5em}

\newlength{\inventoryColC}
\settowidth{\inventoryColC}
{World Athletics Indoor Championships Glasgow 2024}
\addtolength{\inventoryColC}{0.5em}

\newlength{\inventoryColD}
\settowidth{\inventoryColD}
{Golden State Warriors vs. Oklahoma City Thunder --- Sceond Quarter}
\addtolength{\inventoryColD}{0.5em}

\newlength{\inventoryColE}
\settowidth{\inventoryColE}{\textbf{15:32:32}}
\addtolength{\inventoryColE}{0.5em}

\newlength{\inventoryColF}
\settowidth{\inventoryColF}{\textbf{\#Comm.}}
\addtolength{\inventoryColF}{0.5em}

\newlength{\inventoryColG}
\settowidth{\inventoryColG}
{\makecell[r]{\textbf{\#Boxed}\\\textbf{Comm.}}}
\addtolength{\inventoryColG}{0.5em}

\begin{table*}[!tp]
\centering
\caption{\textbf{Complete video inventory of Video2Commentary-Bench.}
\#Comm. denotes the total number of commentary segments, and
\#Boxed Comm. denotes the number of segments associated with
at least one visual evidence box.}
\label{tab:video_inventory}
\small

\resizebox{\textwidth}{!}{%
\begin{tabular}{@{}
w{l}{\inventoryColA}
w{l}{\inventoryColB}
w{l}{\inventoryColC}
w{l}{\inventoryColD}
w{r}{\inventoryColE}
w{r}{\inventoryColF}
w{r}{\inventoryColG}
@{}}
\toprule
\textbf{\#} &
\textbf{Sport} &
\textbf{Competition} &
\textbf{Competition Unit} &
\textbf{Dur.} &
\textbf{\#Comm.} &
\makecell[r]{\textbf{\#Boxed}\\\textbf{Comm.}} \\
\midrule

1 & Running & World Athletics Championships Budapest 2023 & Men's 800m Final & 10:01 & 28 & 23 \\
2 & Running & World Athletics Championships Doha 2019 & Men's 800m Final & 06:01 & 20 & 20 \\
3 & Running & World Athletics U20 Championships Tampere 2018 & Men's 800m Final & 07:28 & 26 & 23 \\
4 & Running & World Indoor Championships Kujawy Pomorze 2026 & Men's 800m Final & 09:56 & 26 & 25 \\
5 & Running & World Athletics Championships Budapest 2023 & Women's 800m Final & 10:19 & 36 & 31 \\
6 & Running & IAAF World Championships London 2017 & Women's 800m Final & 09:38 & 22 & 19 \\
7 & Running & World Indoor Championships Kujawy Pomorze 2026 & Women's 800m Final & 10:34 & 38 & 31 \\
8 & Running & World Athletics Championships London 2017 & Women's 800m Semi-Finals 1 & 05:38 & 15 & 15 \\
9 & Running & World Athletics Championships London 2017 & Women's 800m Semi-Finals 2 & 06:22 & 38 & 32 \\
10 & Running & World Athletics Championships London 2017 & Women's 800m Semi-Finals 3 & 05:31 & 20 & 18 \\
11 & Running & World Athletics Championships Doha 2019 & Women's 800m Final & 06:03 & 18 & 18 \\
12 & Running & World Athletics Indoor Championships Glasgow 2024 & Women's 800m Final & 08:43 & 22 & 19 \\
13 & Running & World Indoor Championships Nanjing 2025 & Women's 800m Final & 08:11 & 19 & 16 \\
14 & Running & World Athletics Relays Gaborone 2026 & Men's 4$\times$400m Final & 13:02 & 50 & 32 \\

\addlinespace[2pt]

15 & Swim & World Swimming Championships 2022 Melbourne & Women's 100m Freestyle Final & 07:29 & 36 & 22 \\
16 & Swim & World Swimming Championships 2022 Melbourne & Men's 100m Freestyle Final & 06:40 & 22 & 15 \\
17 & Swim & World Swimming Championships 2022 Melbourne & Women's 50m Backstroke SemiFinals 1 & 04:55 & 20 & 14 \\
18 & Swim & World Swimming Championships 2022 Melbourne & Women's 50m Backstroke SemiFinals 2 & 04:57 & 16 & 10 \\
19 & Swim & World Swimming Championships 2022 Melbourne & Men's 50m Backstroke SemiFinals 1 & 05:29 & 25 & 18 \\
20 & Swim & World Swimming Championships 2022 Melbourne & Men's 50m Backstroke SemiFinals 2 & 06:42 & 20 & 12 \\
21 & Swim & World Swimming Championships 2022 Melbourne & Women's 200m Butterfly Final & 08:35 & 30 & 20 \\
22 & Swim & World Swimming Championships 2022 Melbourne & Men's 200m Butterfly Final & 09:16 & 28 & 19 \\
23 & Swim & World Swimming Championships 2022 Melbourne & Women's 100m Breaststorke Final & 07:04 & 23 & 14 \\
24 & Swim & World Swimming Championships 2022 Melbourne & Men's 100m Breaststroke Final & 06:59 & 24 & 16 \\
25 & Swim & World Swimming Championships 2022 Melbourne & Women's 100m Individual Medley Semifinals 1 & 05:14 & 23 & 14 \\
26 & Swim & World Swimming Championships 2022 Melbourne & Women's 100m Individual Medley Semifinals 2 & 05:18 & 19 & 13 \\
27 & Swim & World Swimming Championships 2022 Melbourne & Men's 100m Individual Medley Semifinals 1 & 05:49 & 21 & 14 \\
28 & Swim & World Swimming Championships 2022 Melbourne & Men's 100m Individual Medley Semifinals 2 & 06:51 & 31 & 19 \\
29 & Swim & World Swimming Championships 2022 Melbourne & Men's 400m Freestyle Final & 10:21 & 33 & 25 \\
30 & Swim & World Swimming Championships 2022 Melbourne & Women's 4$\times$50m Freestyle Final & 07:52 & 38 & 26 \\
31 & Swim & World Swimming Championships 2022 Melbourne & Men's 4$\times$50m Freestyle Final & 08:24 & 25 & 15 \\

\addlinespace[2pt]

32 & Free Skate & Milano Cortina 2026 Winter Olympics & Men Single Skating Free Skating 1(Li Yu-Hsiang) & 07:40 & 29 & 20 \\
33 & Free Skate & Milano Cortina 2026 Winter Olympics & Men Single Skating Free Skating 2(Donovan Carrillo) & 07:55 & 22 & 15 \\
34 & Free Skate & Milano Cortina 2026 Winter Olympics & Men Single Skating Free Skating 5(Adam Hagara) & 07:54 & 21 & 14 \\
35 & Free Skate & Milano Cortina 2026 Winter Olympics & Men Single Skating Free Skating 7(Aleksandr Selevko) & 08:43 & 23 & 16 \\
36 & Free Skate & Milano Cortina 2026 Winter Olympics & Men Single Skating Free Skating 12(Jin Boyang) & 07:41 & 16 & 10 \\
37 & Free Skate & Milano Cortina 2026 Winter Olympics & Men Single Skating Free Skating 16(Sato Shun) & 08:04 & 22 & 19 \\
38 & Free Skate & Milano Cortina 2026 Winter Olympics & Men Single Skating Free Skating 19(Cha Junhwan) & 08:31 & 23 & 19 \\
39 & Free Skate & Milano Cortina 2026 Winter Olympics & Men Single Skating Free Skating 20(Mikhal Shaidorov) & 08:05 & 26 & 19 \\
40 & Free Skate & Milano Cortina 2026 Winter Olympics & Men Single Skating Free Skating 21(Daniel Grassl) & 08:16 & 26 & 19 \\
41 & Free Skate & Milano Cortina 2026 Winter Olympics & Men Single Skating Free Skating 24(Ilia Malinin) & 08:30 & 28 & 18 \\
42 & Free Skate & Milano Cortina 2026 Winter Olympics & Women Single Skating Free Skating 1(Lorine Schild) & 07:54 & 20 & 15 \\
43 & Free Skate & Milano Cortina 2026 Winter Olympics & Women Single Skating Free Skating 4(Kimmy Repond) & 08:01 & 26 & 21 \\
44 & Free Skate & Milano Cortina 2026 Winter Olympics & Women Single Skating Free Skating 7(Lara Naki Gutmann) & 08:24 & 26 & 24 \\
45 & Free Skate & Milano Cortina 2026 Winter Olympics & Women Single Skating Free Skating 9(Julia Sauter) & 08:05 & 27 & 22 \\
46 & Free Skate & Milano Cortina 2026 Winter Olympics & Women Single Skating Free Skating 12(Amber Glenn) & 08:14 & 20 & 19 \\
47 & Free Skate & Milano Cortina 2026 Winter Olympics & Women Single Skating Free Skating 15(Niina Petrokina) & 08:00 & 28 & 26 \\
48 & Free Skate & Milano Cortina 2026 Winter Olympics & Women Single Skating Free Skating 17(Isabeau Levito) & 07:41 & 23 & 18 \\
49 & Free Skate & Milano Cortina 2026 Winter Olympics & Women Single Skating Free Skating 18(Loena Hendrickx) & 07:49 & 24 & 22 \\
50 & Free Skate & Milano Cortina 2026 Winter Olympics & Women Single Skating Free Skating 20(Adeliia Petrosian) & 08:40 & 26 & 22 \\
51 & Free Skate & Milano Cortina 2026 Winter Olympics & Women Single Skating Free Skating 24(Naka Ami) & 08:38 & 22 & 18 \\

\addlinespace[2pt]

52 & Basketball & 2016 NBA Regular Season (Feb27 2016) & Golden State Warriors vs. Oklahoma City Thunder --- First Quarter & 20:19 & 89 & 64 \\
53 & Basketball & 2016 NBA Regular Season (Feb27 2016) & Golden State Warriors vs. Oklahoma City Thunder --- Sceond Quarter & 22:57 & 103 & 79 \\
54 & Basketball & 2016 NBA Regular Season (Feb27 2016) & Golden State Warriors vs. Oklahoma City Thunder --- Third Quarter & 26:19 & 118 & 100 \\
55 & Basketball & 2016 NBA Regular Season (Feb27 2016) & Golden State Warriors vs. Oklahoma City Thunder --- Fourth Quarter & 31:14 & 135 & 117 \\
56 & Basketball & 2016 NBA Regular Season (Feb27 2016) & Golden State Warriors vs. Oklahoma City Thunder --- Overtime & 20:20 & 74 & 66 \\

\addlinespace[2pt]

57 & Fencing & FIE World Championships Hong Kong 2026 & Men's Individual Foil Semifinal 2 & 11:52 & 58 & 49 \\
58 & Fencing & 2026 NCAA Fencing Championships & Women's Individual Epée Final & 18:25 & 77 & 68 \\
59 & Fencing & Tokyo 2020 Olympics & Women's Individual Epée Gold Medal Match & 22:44 & 94 & 88 \\
60 & Fencing & London 2012 Olympics & Men's Individual Sabre Semifinal 1 & 13:14 & 54 & 45 \\

\addlinespace[2pt]

61 & High Jump & Paris 2024 Olympics & Men's High Jump Final 1- 2.17m & 13:29 & 52 & 47 \\
62 & High Jump & Paris 2024 Olympics & Men's High Jump Final 2- 2.22m & 16:24 & 60 & 54 \\
63 & High Jump & Paris 2024 Olympics & Men's High Jump Final 3- 2.27m & 21:14 & 82 & 77 \\
64 & High Jump & Paris 2024 Olympics & Men's High Jump Final 4- 2.31m & 21:15 & 81 & 74 \\
65 & High Jump & Paris 2024 Olympics & Men's High Jump Final 5- 2.34m & 13:35 & 39 & 38 \\
66 & High Jump & Paris 2024 Olympics & Men's High Jump Final 6- 2.36m & 10:43 & 48 & 45 \\

\addlinespace[2pt]

67 & Pole Vault & Tokyo 2020 Olympics & Men's Pole Vault Final 1- 5.55m & 28:28 & 111 & 85 \\
68 & Pole Vault & Tokyo 2020 Olympics & Men's Pole Vault Final 2- 5.70m & 34:28 & 97 & 84 \\
69 & Pole Vault & Tokyo 2020 Olympics & Men's Pole Vault Final 3- 5.80m & 39:26 & 126 & 109 \\

\addlinespace[2pt]
\bottomrule
\end{tabular}%
}
\end{table*}

\begin{table*}[!tp]
\centering
\ContinuedFloat
\caption[]{\textbf{Complete video inventory of
Video2Commentary-Bench (continued).}}
\small

\resizebox{\textwidth}{!}{%
\begin{tabular}{@{}
w{l}{\inventoryColA}
w{l}{\inventoryColB}
w{l}{\inventoryColC}
w{l}{\inventoryColD}
w{r}{\inventoryColE}
w{r}{\inventoryColF}
w{r}{\inventoryColG}
@{}}
\toprule
\textbf{\#} &
\textbf{Sport} &
\textbf{Competition} &
\textbf{Competition Unit} &
\textbf{Dur.} &
\textbf{\#Comm.} &
\makecell[r]{\textbf{\#Boxed}\\\textbf{Comm.}} \\
\midrule

70 & Short Track & ISU Short Track World Tour Gdańsk 2025 & Men's 1000m Final A & 04:51 & 14 & 11 \\
71 & Short Track & ISU Short Track World Tour Gdańsk 2025 & Women's 500m Final B & 04:22 & 18 & 11 \\
72 & Short Track & ISU Short Track World Tour Dordrecht 2025 & Women's 1500m Final B & 07:39 & 22 & 18 \\
73 & Short Track & ISU Short Track World Tour Gdańsk 2025 & Men's 1000m Semifinal 1 & 06:41 & 23 & 18 \\
74 & Short Track & ISU Short Track World Tour Gdańsk 2025 & Women's 1500m Semifinal Heat 1 & 10:35 & 42 & 33 \\
75 & Short Track & ISU Short Track World Tour Dordrecht 2025 & Men's 500m Semifinal Heat 1 & 05:57 & 23 & 20 \\
76 & Short Track & ISU Short Track World Tour Dordrecht 2025 & Men's 500m Semifinal Heat 2 & 03:37 & 12 & 11 \\
77 & Short Track & ISU Short Track World Tour Dordrecht 2025 & Men's 5000m Relay Semifinal Heat 1 & 09:59 & 33 & 27 \\
78 & Short Track & ISU Short Track World Tour Dordrecht 2025 & Women's 1000m Final A & 08:01 & 27 & 24 \\

\addlinespace[2pt]

79 & Badminton & Paris 2024 Olympics & Men's Singles Badminton Gold Medal Match Game 1 & 30:54 & 98 & 93 \\
80 & Badminton & Paris 2024 Olympics & Men's Singles Badminton Gold Medal Match Game 2 & 32:20 & 90 & 84 \\
81 & Badminton & Tokyo 2020 Olympics & Men's Doubles Badminton Bronze Medal Match Game 1 & 23:03 & 64 & 57 \\

\midrule
\rowcolor[RGB]{230,240,252}
\multicolumn{4}{l}{\textbf{Total (81 videos)}} &
\textbf{15:32:32} &
\textbf{3,254} &
\textbf{2,680} \\
\bottomrule
\end{tabular}%
}
\end{table*}

\endgroup
\par

\subsection{Annotation Guidelines and Examples}

\subsubsection{Annotation Format.}

Each annotation records a commentary utterance, its start and end times, and its transcribed text, as detailed in Table~\ref{tab:annotation_format}. When part of an utterance corresponds to visible evidence, we associate it with one or more bounding boxes. Each box records the corresponding video frame, timestamp, position and size as percentages of the frame dimensions, and the associated commentary phrase. Each box also includes a \texttt{labels} field indicating the information required to generate the corresponding commentary: \textbf{Visual-Only} requires visual information alone; \textbf{Knowledge-Only} requires background knowledge without visual information once the target entity is specified; and \textbf{Both} requires visual information and background knowledge jointly. An utterance may have multiple boxes covering different participants, objects or moments. Utterances without identifiable visual evidence retain their text and timestamps without associated boxes.

\begin{table*}[t]
\centering
\caption{\textbf{Structure of commentary and visual-clue annotations in Video2Commentary-Bench.} Each commentary utterance includes its transcript, temporal boundaries, and associated visual clue boxes. Box-level fields specify the clue location, corresponding commentary phrase, and information type (Visual-Only, Knowledge-Only or Both).}
\label{tab:annotation_format}
\small
\setlength{\tabcolsep}{5pt}
\renewcommand{\arraystretch}{1.08}

\begin{tabularx}{\textwidth}{@{}lX@{}}
\toprule
\textbf{Field} & \textbf{Description} \\
\midrule

\texttt{start, end} &
Start and end times of the commentary utterance in the original video. \\

\texttt{text} &
Full transcript of the commentary utterance. \\

\texttt{bbox} &
List of visual clue boxes associated with the utterance. The list may be empty or absent when no identifiable visual clue is available. \\

\texttt{frame} &
Video frame number on which the box is annotated. \\

\texttt{time} &
Timestamp of the annotated frame in the original video, in seconds. \\

\texttt{x, y} &
Position of the box's upper-left corner, expressed as percentages of the frame width and height. \\

\texttt{width, height} &
Size of the box, expressed as percentages of the frame width and height. \\

\texttt{rotation} &
Rotation angle of the box; zero indicates no rotation. \\

\texttt{description} &
Commentary text associated with the box. Angle brackets identify the entity enclosed by the box. \\

\texttt{labels} &
Information required to generate the associated commentary: \textbf{Visual-Only}, visual information alone; \textbf{Knowledge-Only}, background knowledge without visual information once the target entity is specified; \textbf{Both}, visual information and background knowledge jointly. \\

\bottomrule
\end{tabularx}
\end{table*}

\subsubsection{Annotation Examples}

We present representative examples across six commentary scenarios: Athlete Introduction, Continuous Actions, Athlete Comparison, Athlete Interaction, Multi-Athlete Reference and Outcome Awareness. These examples illustrate how commentary phrases are linked to visual clue involving different participants and moments, including cases that require multiple boxes or reference previously observed events. Together, they demonstrate how our annotations capture diverse relationships between sports commentary and its supporting visual clues.

\begin{figure*}[t]
    \centering
    \includegraphics[width=\textwidth]{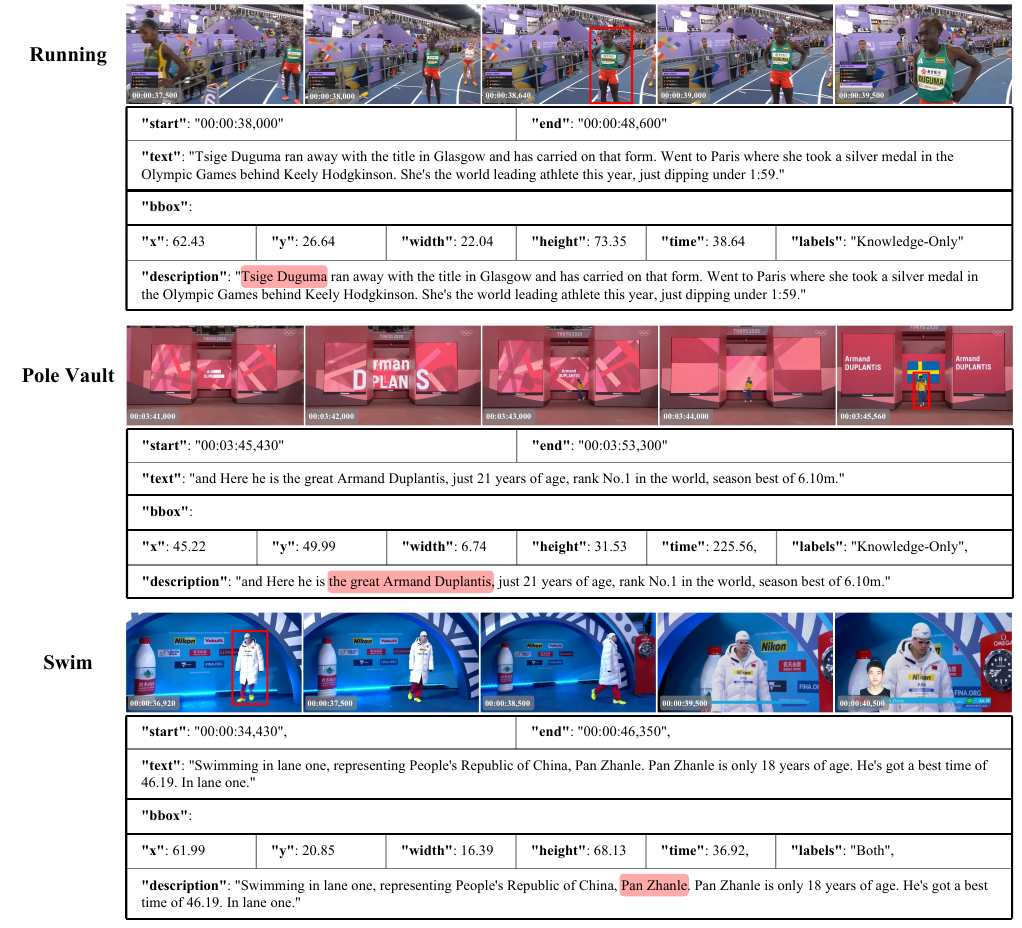}
    \caption{\textbf{Annotation Example 1 (Athlete Introduce).} This scenario introduces an individual athlete’s identity, competition background or past achievements.}
    \label{fig:S1_Athlete_introduce}
\end{figure*}

\paragraph{Athlete Introduction.} This scenario introduces an individual athlete’s identity, competition background or past achievements. When commentary introduces a visible athlete, we annotate the athlete with a timestamped bounding box and link the box to the corresponding mention in the commentary, as shown in Figure~\ref{fig:S1_Athlete_introduce}. Each box is further labeled as Visual-Only, Knowledge-Only or Both according to whether the associated commentary requires visual information, background knowledge or their combination.

\begin{figure*}[t]
    \centering
    \includegraphics[width=\textwidth]{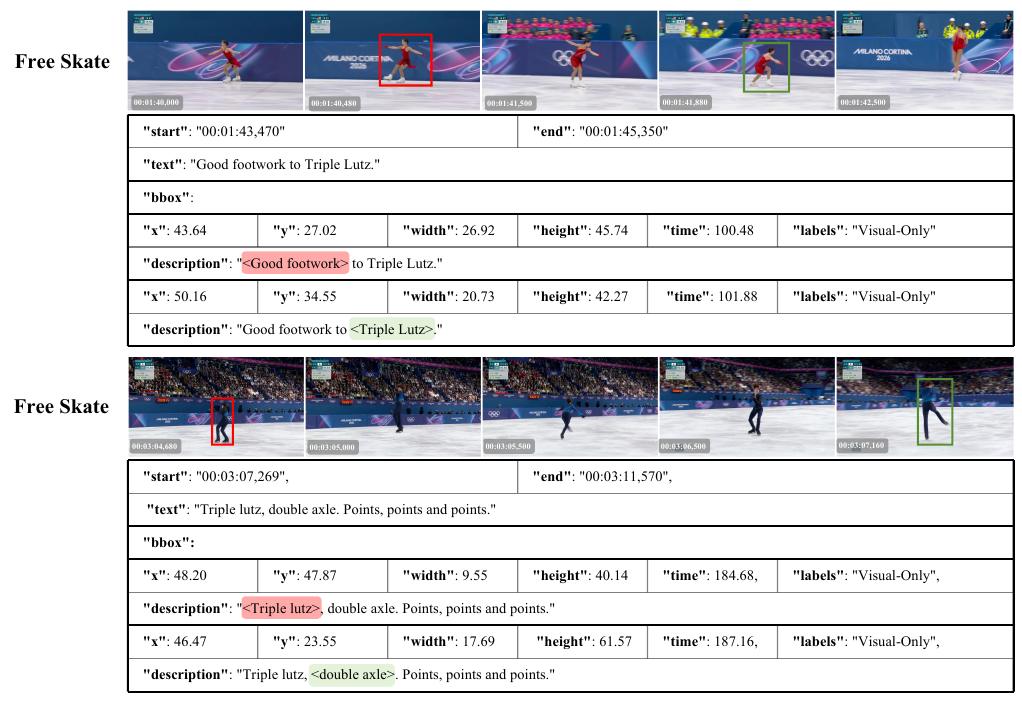}
    \caption{\textbf{Annotation Example 2 (Continuous Actions).} This scenario covers commentary describing a sequence of actions unfolding over time.}
    \label{fig:S2_Continuous_actions}
\end{figure*}

\paragraph{Continuous Actions.} This scenario covers commentary describing a sequence of actions unfolding over time. As illustrated in Figure~\ref{fig:S2_Continuous_actions}, we annotate the relevant athlete or object at the onset of each described action and link each timestamped bounding box to the corresponding commentary phrase. A single utterance may therefore include multiple boxes for the same athlete at different moments, preserving the temporal order and correspondence between successive actions and their supporting visual evidence.

\begin{figure*}[t]
    \centering
    \includegraphics[width=\textwidth]{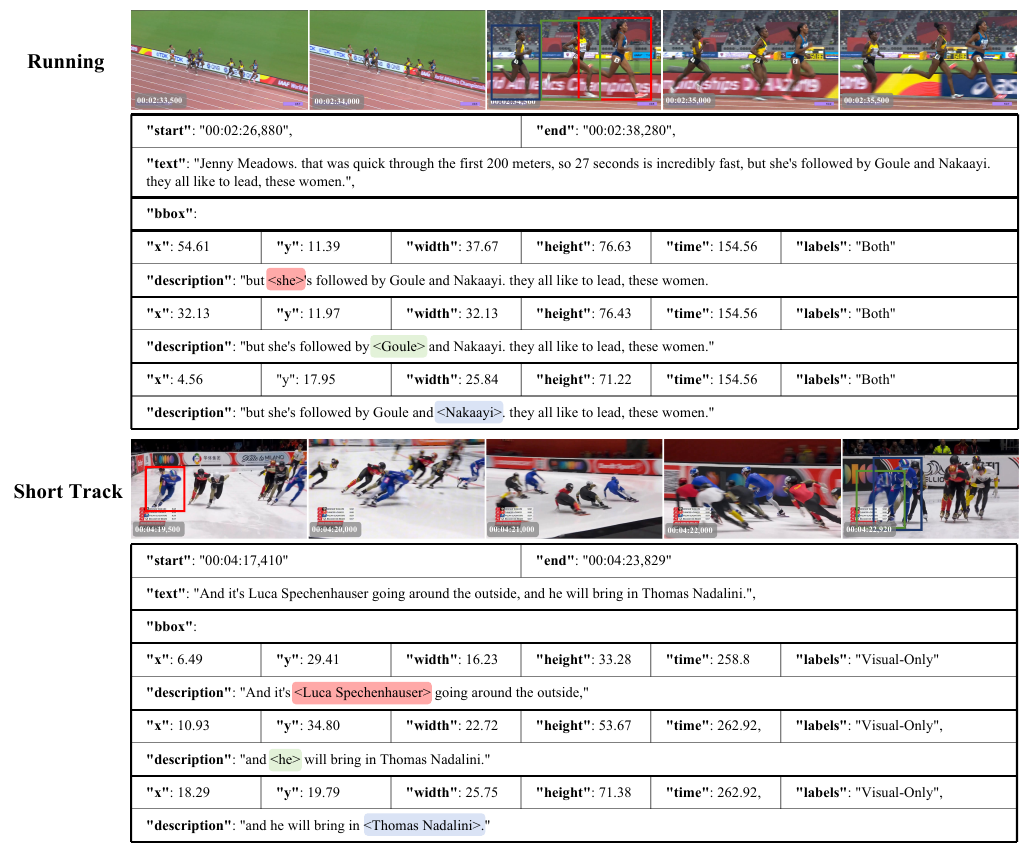}
    \caption{\textbf{Annotation Example 3 (Athlete Comparison).} This scenario covers commentary comparing two or more athletes in terms of their performance, positions or competitive status.}
    \label{fig:S3_Athlete_comparison}
\end{figure*}

\paragraph{Athlete Comparison.} This scenario covers commentary comparing two or more athletes in terms of their performance, positions or competitive status. As illustrated in Figure~\ref{fig:S3_Athlete_comparison}, we annotate each athlete separately and link each timestamped bounding box to the corresponding commentary phrase. The boxes may refer to athletes appearing in the same frame or at different moments, making the subjects of the comparison explicit while preserving their individual visual references.

\begin{figure*}[t]
    \centering
    \includegraphics[width=\textwidth]{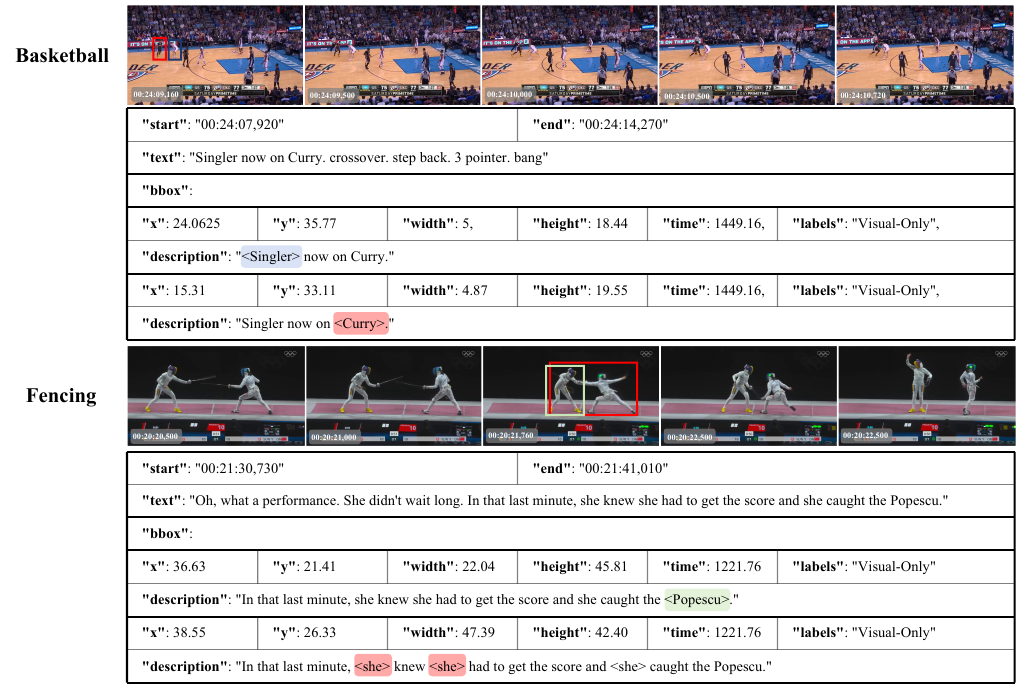}
    \caption{\textbf{Annotation Example 4 (Athlete Interaction).} This scenario covers commentary describing interactions between two or more athletes.}
    \label{fig:S4_Athlete_interaction}
\end{figure*}

\paragraph{Athlete Interaction.} This scenario covers commentary describing interactions between two or more athletes, such as overtaking, defending or competing for position. As illustrated in Figure~\ref{fig:S4_Athlete_interaction}, we annotate each athlete involved in the interaction separately and link each timestamped bounding box to the corresponding commentary phrase. The boxes may refer to athletes appearing in the same frame or at different moments, making their respective roles explicit while capturing how the interaction unfolds over time.

\begin{figure*}[t]
    \centering
    \includegraphics[width=\textwidth]{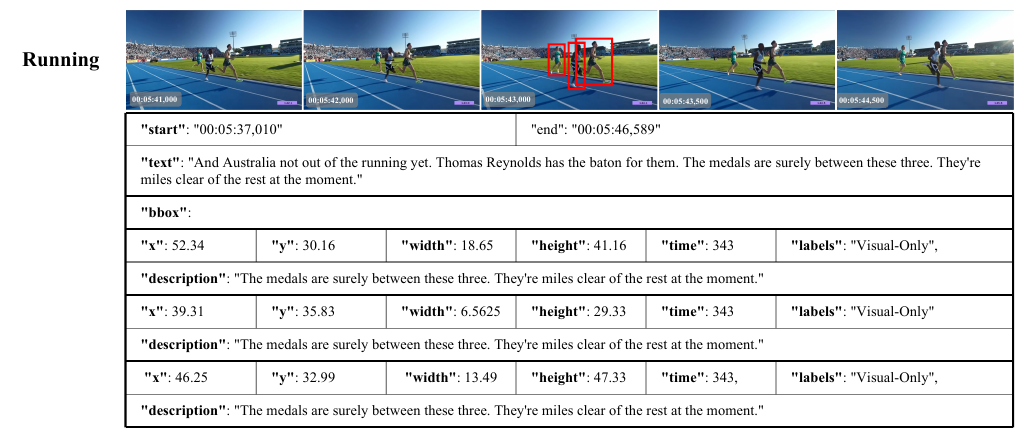}
    \caption{\textbf{Annotation Example 5 (Multi-Athlete Reference).} This scenario covers commentary that collectively refers to multiple athletes through a single expression.}
    \label{fig:S5_Multi-Athlete_reference}
\end{figure*}

\paragraph{Multi-Athlete Reference.} This scenario covers commentary that collectively refers to multiple athletes through a single expression. As illustrated in Figure~\ref{fig:S5_Multi-Athlete_reference}, we annotate each referenced athlete with a separate timestamped bounding box, making the individual visual targets of the collective reference explicit.

\begin{figure*}[t]
    \centering
    \includegraphics[width=\textwidth]{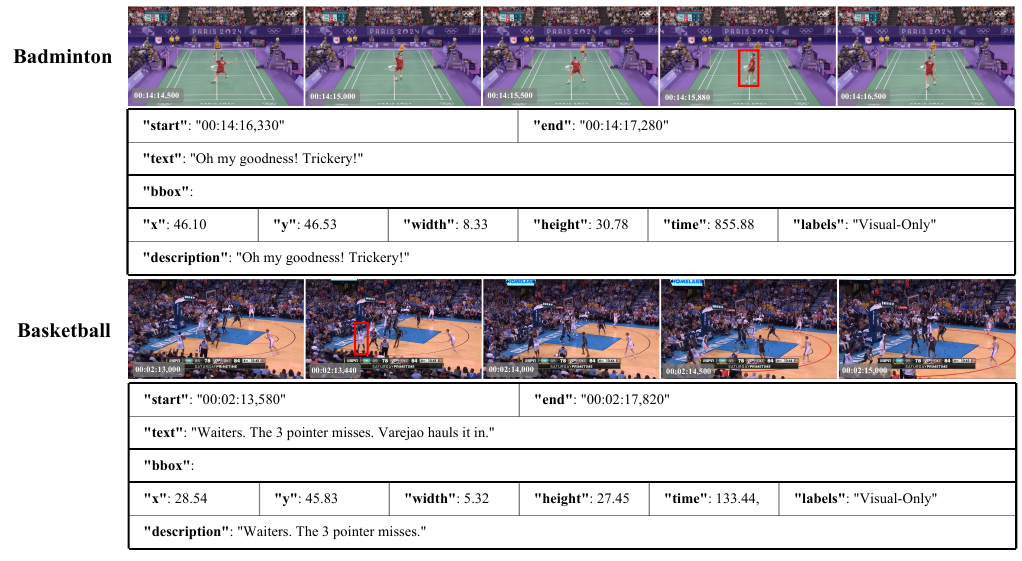}
    \caption{\textbf{Annotation Example 6 (Outcome Awareness).} This scenario focuses on commentary describing the competitive outcomes of athletes' actions rather than directly describing the athletes or their actions.}
    \label{fig:S6_Outcome_awareness}
\end{figure*}

\paragraph{Outcome Awareness.}
This scenario focuses on commentary describing the competitive outcomes of athletes' actions rather than directly describing the athletes or their actions. As shown in Figure~\ref{fig:S6_Outcome_awareness}, we annotate the athlete responsible for the outcome with a timestamped bounding box and link it to the corresponding commentary phrase. Although the described outcome may not be directly visible within the annotated region, this scenario requires models to track the actions of visual entities and their resulting outcomes.

\section{More Details in Evaluation}

\subsection{Main task: Causal Streaming Commentary Generation}

\subsubsection{Pipeline for Main Task}

We first sample video frames at 1 FPS, recording the original-video timestamp and global frame index for each frame. The sampled frames are stored in LMDB, and their width and height are reduced to half of the original resolution before being fed into the model. The frames are then divided chronologically into non-overlapping batches, each covering 10 seconds of video, to simulate continuous streaming input.

During streaming generation, the model sequentially receives the current batch of frames, their corresponding timestamps and the complete history of previously generated commentary. Based only on the observed frames and historical context, the model determines whether commentary is needed. If an event warrants commentary, the model selects one or more frames from the current batch and generates the corresponding commentary text for each selected frame; otherwise, it returns an empty output. Each prediction contains the generated commentary and its selected frame index, which is linked to the original-video timestamp.

After each batch, the predictions are saved to a JSON file and incorporated into the commentary history for subsequent batches. All batches within the same video are processed sequentially in chronological order, ensuring that the model can only access previously observed visual information and preventing future-frame leakage, thereby satisfying the causal constraints of streaming commentary generation.

\subsubsection{Evaluation Metrics for Main Task}

We evaluate streaming commentary generation from four perspectives: commentary triggering and temporal accuracy, commentary quality, causal consistency, and joint performance. We first establish temporal correspondences between predicted and reference commentaries, followed by a quality assessment of matched pairs using GPT-6.1 Sol as the LLM judge.

\paragraph{Commentary Triggering and Temporal Accuracy.} We establish chronological one-to-one correspondences between predicted and reference commentaries based on their trigger times. Specifically, we use the predicted trigger timestamp and the start time of the reference commentary for matching. A prediction is eligible for matching when the absolute temporal difference does not exceed a threshold $\delta$. We employ dynamic programming to maximize the number of valid matches while preserving chronological order, and then minimize the total absolute temporal error among solutions with the same number of matches. Each prediction and reference can participate in at most one match. The matching process relies solely on temporal information, without considering the semantic similarity of commentary texts. Unmatched predictions and references are treated as false positives and false negatives respectively. We use $\delta=2.0\,\mathrm{s}$ as the primary threshold and additionally evaluate thresholds of $1.0$ and $5.0\,\mathrm{s}$. Matching is performed independently within each video, and dataset-level metrics are computed by pooling matched pairs and counts across videos.

Let $\mathcal{M}_{\delta}$ denote the set of matched prediction-reference pairs, and let $N_p$ and $N_g$ denote the total numbers of predicted and reference commentaries respectively. We compute Trigger F1 (Trig.F1) as

\begin{equation}
\mathrm{Trig.F1}
=
\frac{2|\mathcal{M}_{\delta}|}{N_p+N_g}.
\end{equation}

We further evaluate temporal accuracy using the Mean Temporal Error (MTE) and Mean Signed Delay (MSD):

\begin{equation}
\mathrm{MTE}
=
\frac{1}{|\mathcal{M}_{\delta}|}
\sum_{(i,j)\in\mathcal{M}_{\delta}}
|\hat{t}_i-t_j|,
\end{equation}

\begin{equation}
\mathrm{MSD}
=
\frac{1}{|\mathcal{M}_{\delta}|}
\sum_{(i,j)\in\mathcal{M}_{\delta}}
(\hat{t}_i-t_j),
\end{equation}
where $\hat{t}_i$ denotes the predicted trigger time and $t_j$ denotes the reference commentary start time. A positive MSD indicates delayed commentary, while a negative value indicates early commentary.

\begin{table*}[t]
\centering
\caption{\textbf{Evaluation criteria for commentary quality.} Each criterion is judged as \texttt{MET}, \texttt{UNMET}, or \texttt{NA}. Visual-clue items are evaluated separately with a weight of 8.}
\label{tab:S1_Evaluation_criteria}

\small
\setlength{\tabcolsep}{4pt}
\renewcommand{\arraystretch}{1.12}

\begin{tabular*}{\textwidth}{@{\extracolsep{\fill}}lcl@{}}
\toprule
\textbf{Criterion} & \textbf{Weight} & \textbf{Description} \\
\midrule
Core Event      & 10 & Conveys at least one central event or key point from the reference. \\
Entities        & 9  & Correctly identifies important athletes, teams, officials, and other entities. \\
Action          & 9  & Accurately describes the principal sports action. \\
Outcome         & 8  & Accurately describes results, consequences, score changes, or game states. \\
Context         & 5  & Remains consistent with the surrounding competition context. \\
Relevance       & 5  & Addresses the annotated event rather than unrelated broadcast details. \\
Informativeness & 4  & Provides specific and useful information rather than vague observations. \\
Factuality      & 10 & Avoids contradictions and unsupported specific claims. \\
Non-redundancy  & 4  & Adds new information without merely repeating recent commentary. \\
Clarity         & 2  & Uses clear, coherent language suitable for sports commentary. \\
\bottomrule
\end{tabular*}
\end{table*}

\paragraph{Commentary Quality.}
We use GPT-6.1-Sol as the LLM judge to assess each matched prediction against its reference commentary, up to ten preceding model-generated commentaries, and annotated visual-clue descriptions. As summarized in Table~\ref{tab:S1_Evaluation_criteria}, the evaluation consists of ten general criteria: core event, entities, action, outcome, context, relevance, informativeness, factuality, non-redundancy, and clarity. Each criterion receives a \texttt{MET}, \texttt{UNMET} or \texttt{NA} judgment. In addition, each distinct annotated visual clue is independently evaluated with a weight of $8$, using \texttt{MET} or \texttt{UNMET}. Bounding boxes associated with the same visual-clue description are consolidated into a single evidence item.

For each matched prediction-reference pair $(i,j)$, we calculate a normalized quality score $R_{ij}$:

\begin{equation}
R_{ij} =
\frac{
\sum_{k\in\mathcal{A}_{ij}} w_k s_{ijk}
+
8\sum_{e\in\mathcal{V}_{ij}} v_{ije}
}{
\sum_{k\in\mathcal{A}_{ij}} w_k
+
8|\mathcal{V}_{ij}|
},
\end{equation}
where $\mathcal{A}_{ij}$ denotes the applicable general criteria, $\mathcal{V}_{ij}$ represents the distinct visual-clue items, and $w_k$ is the weight of criterion $k$. Both $s_{ijk}$ and $v_{ije}$ equal $1$ for \texttt{MET} and $0$ for \texttt{UNMET}. General criteria judged as \texttt{NA} are excluded from both the numerator and denominator.

The Content Score (Cont.) is calculated as the average quality score over matched commentary pairs:

\begin{equation}
\mathrm{Cont.}
=
\frac{1}{|\mathcal{M}_{\delta}|}
\sum_{(i,j)\in\mathcal{M}_{\delta}} R_{ij}.
\end{equation}

\paragraph{Causal Consistency.} We evaluate whether correctly expressed visual clues are temporally available when the corresponding commentary is generated. For each matched prediction, only visual-clue items judged as \texttt{MET} and associated with valid evidence timestamps are considered assessable.

Let $\mathcal{E}_{ij}$ denote the set of assessable visual clues for a matched pair $(i,j)$, and let $\tau_{je}$ denote the earliest annotated timestamp of clue $e$. A clue is considered causally valid if

\begin{equation}
\hat{t}_i+\delta_c \geq \tau_{je},
\end{equation}
where $\delta_c=1.0\,\mathrm{s}$ is the causal tolerance.

For each matched pair with at least one assessable clue, its causal score $C_{ij}$ is defined as

\begin{equation}
C_{ij}
=
\frac{
\sum_{e\in\mathcal{E}_{ij}}
\mathbb{I}(\hat{t}_i+\delta_c\geq\tau_{je})
}{
|\mathcal{E}_{ij}|
},
\end{equation}
where $\mathbb{I}(\cdot)$ is the indicator function.

Dataset-level Causal Consistency (Caus.) is computed as the total number of causally valid clues divided by the total number of assessable clues across matched commentaries:

\begin{equation}
\mathrm{Caus.}
=
\frac{
\sum_{(i,j)\in\mathcal{M}_{\delta}}
\sum_{e\in\mathcal{E}_{ij}}
\mathbb{I}(\hat{t}_i+\delta_c\geq\tau_{je})
}{
\sum_{(i,j)\in\mathcal{M}_{\delta}}
|\mathcal{E}_{ij}|
}.
\end{equation}
Predictions without assessable visual clues are excluded from this statistic. For joint evaluation, we assign $C_{ij}=1$ to such predictions as a neutral causal factor.

\paragraph{Joint Evaluation.} To jointly assess commentary triggering and content quality, we calculate Rubric-F1 as

\begin{equation}
\mathrm{Rubric\text{-}F1}
=
\frac{
2\sum_{(i,j)\in\mathcal{M}_{\delta}}R_{ij}
}{
N_p+N_g
}.
\end{equation}
Unlike the Content Score, Rubric-F1 accounts for missed reference commentaries and redundant predictions through its normalization.

We further incorporate causal consistency into Causal-Weighted F1 (CW-F1):

\begin{equation}
\mathrm{CW\text{-}F1}
=
\frac{
2\sum_{(i,j)\in\mathcal{M}_{\delta}}
R_{ij}C_{ij}
}{
N_p+N_g
}.
\end{equation}
This metric jointly considers triggering accuracy, commentary quality and temporal consistency with annotated visual evidence. Predictions that violate the causal constraint receive a reduced contribution, while unmatched predictions and references are penalized through the denominator.

\subsubsection{More Results for Main Task}

\begin{table*}[t]
\centering
\caption{\textbf{Performance comparison on Main Task across key aspects:} trigger precision (Precision), trigger recall (Recall), trigger F1 (Trigger F1), mean temporal error (Time Error), matched commentary quality (Content Score), quality-weighted trigger F1 (Rubric F1), causal consistency (Causal Cons.) and causal-weighted trigger F1 (Causal-Weighted F1). All scores are percentages except Time Error (seconds).}
\label{tab:setting2_main_results}

\small
\setlength{\tabcolsep}{4pt}
\renewcommand{\arraystretch}{1.12}

\resizebox{\textwidth}{!}{%
\begin{tabular}{@{}lcccccccc@{}}
\toprule
\textbf{Models} &
\textbf{Precision} &
\textbf{Recall} &
\textbf{Trigger F1} &
\textbf{Time Error} &
\textbf{Content Score} &
\textbf{Rubric F1} &
\textbf{Causal Cons.} &
\textbf{Causal-Weighted F1} \\
\midrule
\multicolumn{9}{@{}l}{\textbf{Open-source MLLMs}} \\
\midrule
Qwen3.8-27B
& 20.39 & 66.50 & 31.21 & 0.91
& 31.66 & 9.88 & 50.75 & 8.73 \\

Qwen3.5-9B
& 19.57 & 57.10 & 29.15 & 0.89
& 26.64 & 7.77 & 54.36 & 7.11 \\

Qwen3.5-35B-A3B
& 21.46 & 52.30 & 30.43 & 0.95
& 32.77 & 9.97 & 55.10 & 8.75 \\

Qwen3.5-27B
& 22.03 & 53.72 & 31.25 & 0.95
& 32.42 & 10.13 & 53.85 & 8.94 \\

InternVL3.5-30B-A3B 
& 20.60 & 55.73 & 30.09 & 0.93
& 27.78 & 8.36 & 51.10 & 7.39 \\

InternVL3.5-14B 
& 16.61 & \textbf{71.97} & 26.99 & \textbf{0.82}
& 25.45 & 6.87 & 44.94 & 6.20 \\

GLM-4.6V-Flash 
& 21.72 & 38.41 & 27.75 & 0.92
& 25.33 & 7.03 & 38.71 & 6.33 \\

Gemma4-12B 
& 21.30 & 57.71 & 31.12 & 0.93
& 25.42 & 7.91 & 53.13 & 7.28 \\

Gemma4-26B-A4B 
& 22.49 & 42.78 & 29.48 & 0.93
& 31.13 & 9.18 & 50.43 & 8.36 \\

\midrule
\multicolumn{9}{@{}l}{\textbf{Closed-source MLLMs}} \\
\midrule
GPT-6.1 Sol 
& \textbf{25.68} & 35.77 & 29.90 & 0.97
& \textbf{44.34} & 13.25 & 55.81 & 11.50 \\

Gemini-4 Argon 
& 22.72 & 57.22 & \textbf{32.53} & 0.91
& 43.46 & \textbf{14.14} & \textbf{57.74} & \textbf{12.22} \\

\bottomrule
\end{tabular}%
}
\end{table*}

As shown in Table~\ref{tab:setting2_main_results}, existing MLLMs still struggle with reliable streaming commentary generation. Although some models achieve high recall, their substantially lower precision indicates that many predictions fail to align with reference commentaries within the temporal tolerance. GPT-6.1 Sol achieves the highest content score on matched pairs, whereas Gemini-4 Argon leads in Trigger F1 and both joint metrics. This suggests that higher quality among matched commentaries does not necessarily yield better overall streaming performance. Open-source models achieve competitive triggering performance but remain behind closed-source models in commentary quality. Causal consistency is also limited: even the best model satisfies the temporal constraint for only 57.74\% of assessable visual clues. 

Together, these results highlight the difficulty of coordinating commentary timing, content quality, and consistency with the temporal availability of visual evidence.

\subsubsection{Visualization of Main Task}

\begin{figure*}[t]
    \centering
    \includegraphics[width=\textwidth]{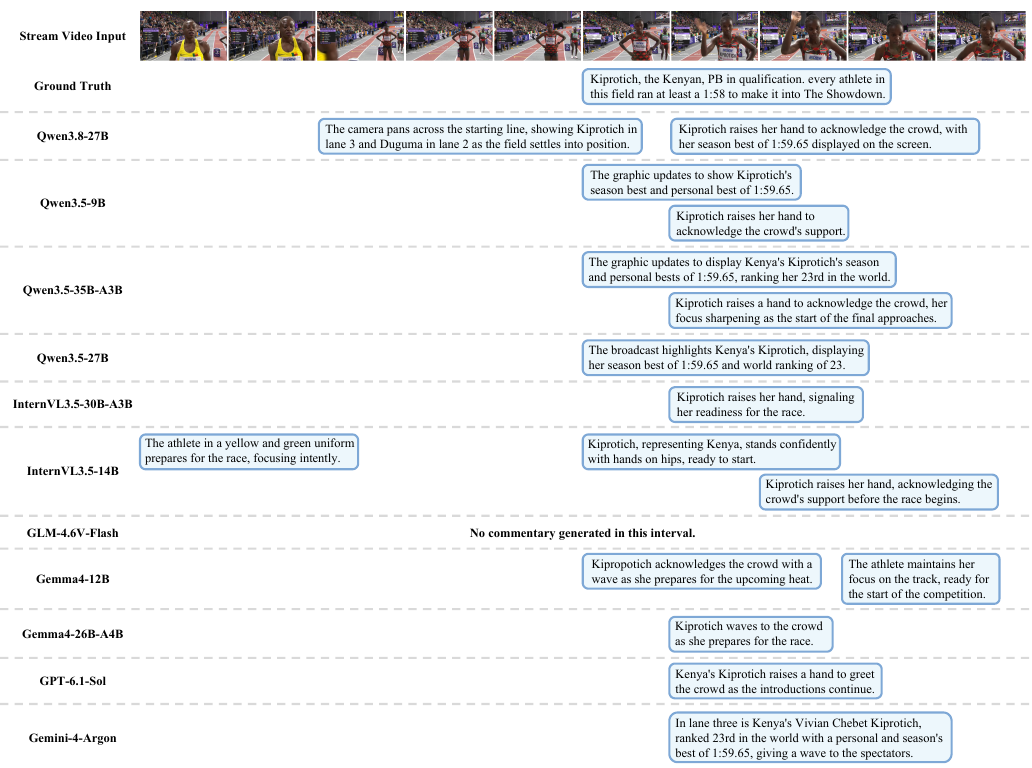}
    \caption{\textbf{The Example 1 of Main Task.} The example is taken from the women’s 800m final at the World Athletics Indoor Championships Glasgow 2024.}
    \label{fig:S7_setting2_example1}
\end{figure*}

\begin{figure*}[t]
    \centering
    \includegraphics[width=\textwidth]{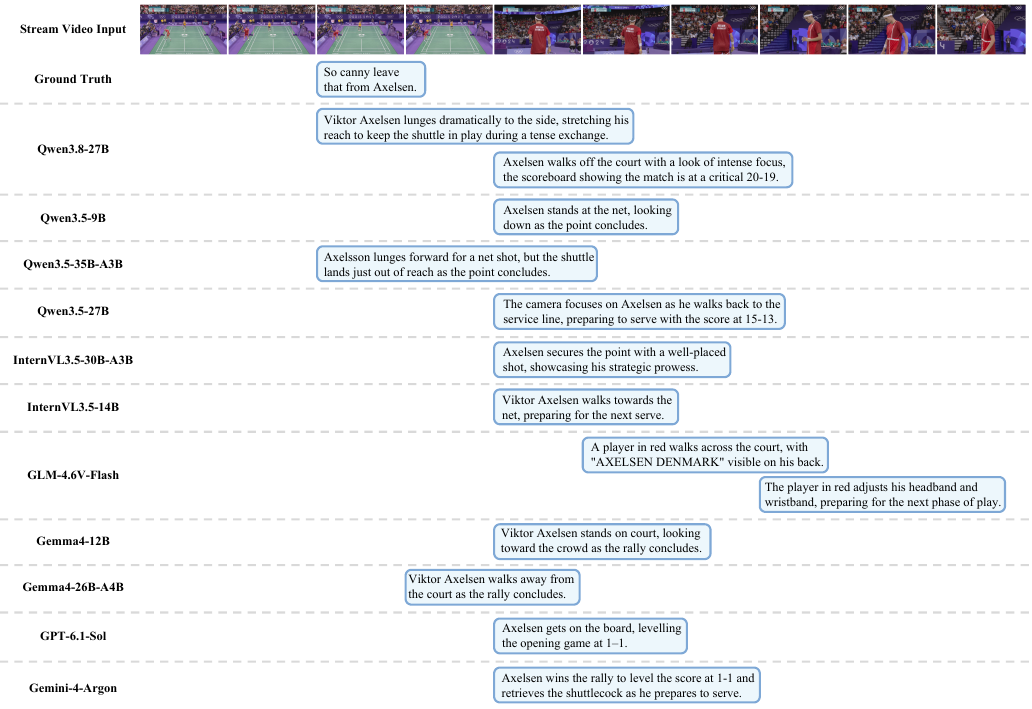}
    \caption{\textbf{The Example 2 of Main Task.} The example is taken from Game 1 of the men’s singles badminton gold medal match between Viktor Axelsen and Kunlavut Vitidsarn at the Paris 2024 Olympics.}
    \label{fig:S8_setting2_example2}
\end{figure*}

\begin{figure*}[t]
    \centering
    \includegraphics[width=\textwidth]{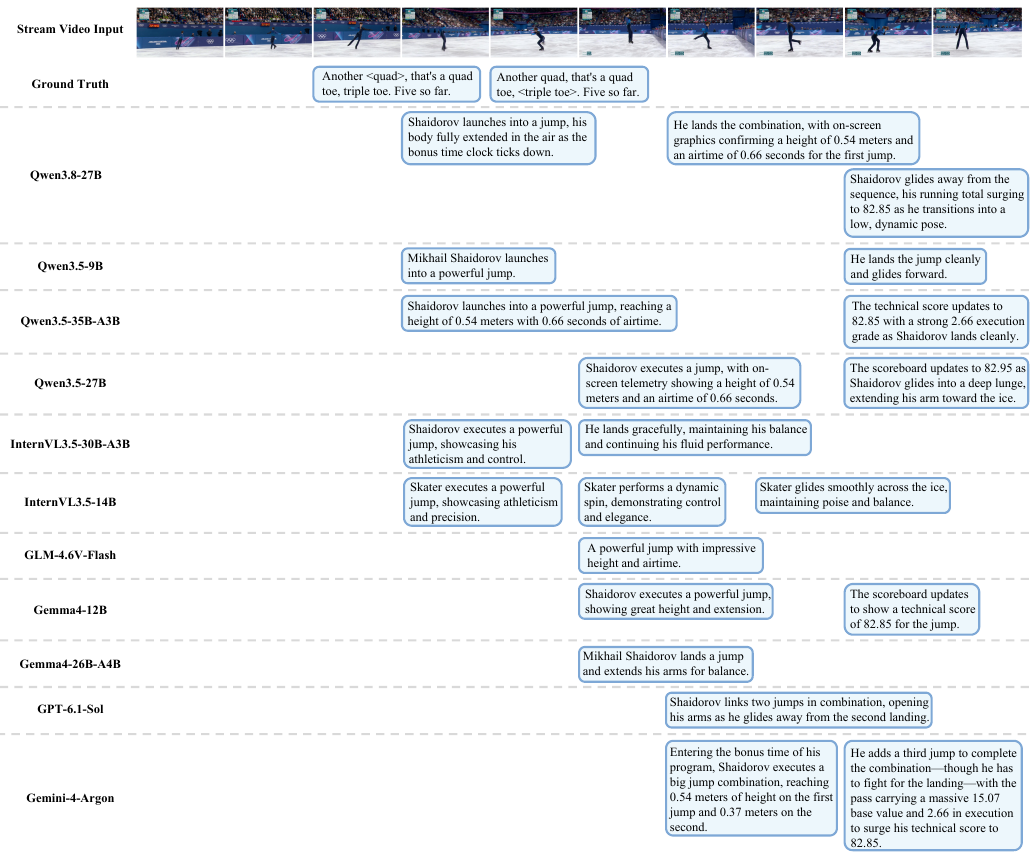}
    \caption{\textbf{The Example 3 of Main Task.} The example is taken from Mikhal Shaidorov’s men’s singles free skating performance at the Milano Cortina 2026 Winter Olympics.}
    \label{fig:S9_setting2_example3}
\end{figure*}

We select three representative examples from different sports to visualize the streaming commentary generated by all 11 evaluated models, as shown in Figures~\ref{fig:S7_setting2_example1}, \ref{fig:S8_setting2_example2} and \ref{fig:S9_setting2_example3}. Each example presents the video frames, reference commentary, and model-generated commentary in chronological order, providing an intuitive comparison of model performance on continuous sports videos and highlighting differences in commentary triggering, generated content, and consistency with visual evidence.

\section{Diagnostic Task 1: Commentary to Spatiotemporal Grounding}

\subsection{Pipeline for Diagnostic Task 1}

For each target commentary segment, we sample the corresponding video context at 1 FPS and retain each frame’s timestamp in the original video. The model receives the competition name, commentary context, target commentary and video frames in chronological order. Given these inputs, it identifies the visual evidence supporting the target commentary and outputs one or more timestamp–bounding-box pairs. Each pair specifies when the evidence appears and where the relevant entity is located, with bounding-box coordinates normalized to a 0–1000 scale.

\subsection{Evaluation Metrics for Diagnostic Task 1}

Since our visual-clue annotations identify representative moments of relevant actions rather than continuous object trajectories, we adopt point-based spatiotemporal localization metrics.

For each commentary description $d$, let $G_d=\{(t_j,B_j)\}$ denote the ground-truth timestamp--bounding-box pairs and $P_d=\{(\hat{t}_i,\hat{B}_i)\}$ denote the corresponding model predictions. When valid segment boundaries are available, ground-truth boxes outside the evaluated segment are removed, yielding $G'_d$. Descriptions with no remaining ground-truth boxes are excluded from evaluation.

\paragraph{Spatiotemporal Matching.} For each temporal tolerance $\delta$, we perform one-to-one matching between predicted and ground-truth boxes using the Hungarian algorithm. The matching first maximizes the number of pairs satisfying $|\hat{t}_i-t_j|\leq\delta$, and then maximizes their total spatial IoU. Matching is performed independently for each retained commentary description within its video. Let $\mathcal{M}_{\delta}$ denote the pooled set of valid matched pairs across all retained descriptions.

The evaluation denominator is defined as
\begin{equation}
N = \sum_d \max\left(|G'_d|,|P_d|\right) + N_{\mathrm{orphan}},
\end{equation}
where $N_{\mathrm{orphan}}$ denotes additional predictions that cannot be assigned to a valid commentary query. Invalid prediction boxes are included in the prediction counts but cannot form valid matches. This formulation penalizes both missing and redundant predictions.

\paragraph{Temporal Localization Accuracy.} We measure temporal localization accuracy as the proportion of successfully matched timestamp-bounding-box pairs:
\begin{equation}
\mathrm{Acc}@\delta = \frac{|\mathcal{M}_{\delta}|}{N}.
\end{equation}
A pair is considered temporally correct when its timestamp difference does not exceed $\delta$, regardless of its spatial IoU.

\paragraph{Spatial Localization Quality.} We evaluate spatial localization using the mean IoU of temporally matched pairs:
\begin{equation}
\mathrm{Matched\text{-}mIoU}@\delta =
\frac{\sum_{(i,j)\in\mathcal{M}_{\delta}}\mathrm{IoU}(\hat{B}_i,B_j)}{|\mathcal{M}_{\delta}|}.
\end{equation}
This metric measures spatial overlap conditioned on successful temporal matching.

\paragraph{Joint Spatiotemporal Localization.} We adopt Point-based Spatiotemporal Intersection over Union (P-STIoU) to jointly evaluate temporal and spatial localization:
\begin{equation}
\mathrm{P\text{-}STIoU}@\delta =
\frac{\sum_{(i,j)\in\mathcal{M}_{\delta}}\mathrm{IoU}(\hat{B}_i,B_j)}{N}.
\end{equation}
Unmatched predictions and ground-truth boxes contribute zero to the numerator. Thus, P-STIoU jointly penalizes temporal localization errors, inaccurate bounding boxes, and missing or redundant predictions.

\paragraph{Mean Temporal Error.} We additionally report the mean absolute timestamp difference over a separate one-to-one temporal assignment. For each retained description, we maximize the number of pairs between valid predictions and ground-truth boxes, then minimize their total absolute temporal error without applying a temporal threshold or considering spatial IoU. Let $\mathcal{T}$ denote the pooled assignments across all retained descriptions:
\begin{equation}
\mathrm{MTE} = \frac{1}{|\mathcal{T}|}\sum_{(i,j)\in\mathcal{T}}|\hat{t}_i-t_j|.
\end{equation}

We evaluate temporal tolerances $\delta\in\{0.5,1.0,2.0\}$ seconds for Acc and P-STIoU, and report Matched-mIoU at $\delta=2.0$ seconds. All accuracy and P-STIoU scores are micro-averaged across evaluated boxes. We use Acc@2s and P-STIoU@2s as the primary metrics in the main results.

\subsection{More results for Diagnostic Task 1}

\begin{table*}[t]
\centering
\caption{\textbf{Complete results on Diagnostic Task1.} All scores are percentages except MTE (seconds). mIoU measures spatial overlap over temporally matched pairs, and
P-STIoU denotes point-based spatiotemporal IoU.}
\label{S3_results_diagnostic_task_1}

\footnotesize
\setlength{\tabcolsep}{3pt}
\renewcommand{\arraystretch}{1.1}

\begin{tabular*}{\textwidth}{@{\extracolsep{\fill}}lrrrrrrrr@{}}
\toprule
\textbf{Models} &
\textbf{Acc@0.5s} &
\textbf{Acc@1.0s} &
\textbf{Acc@2.0s} &
\textbf{MTE} &
\textbf{mIoU@2.0s} &
\textbf{P-STIoU@0.5s} &
\textbf{P-STIoU@1.0s} &
\textbf{P-STIoU@2.0s} \\
\midrule
\multicolumn{9}{@{}l}{\textbf{Open-source MLLMs}} \\
\midrule
Qwen3.8-27B
& 10.59 & 19.72 & 29.93 & 8.13 & 26.51 & 3.08 & 5.46 & 7.94 \\

Qwen3.5-9B
& 6.73 & 14.95 & 24.95 & 12.48 & 11.96 & 0.78 & 1.81 & 2.98 \\

Qwen3.5-35B-A3B
& 8.72 & 16.75 & 26.42 & 7.72 & 19.74 & 1.81 & 3.42 & 5.22 \\

Qwen3.5-27B
& 8.16 & 15.84 & 26.62 & 9.69 & 28.77 & 2.41 & 4.70 & 7.66 \\

InternVL3.5-30B-A3B
& 3.26 & 6.58 & 11.17 & 14.30 & 3.23 & 0.11 & 0.23 & 0.36 \\

InternVL3.5-14B
& 1.74 & 3.54 & 5.61 & 38.00 & 5.64 & 0.10 & 0.19 & 0.32 \\

GLM-4.6V-Flash
& 3.56 & 7.77 & 13.63 & 12.52 & 16.92 & 0.53 & 1.29 & 2.31 \\

Gemma4-12B
& 5.99 & 13.03 & 22.04 & 11.79 & 9.09 & 0.54 & 1.19 & 2.00 \\

Gemma4-26B-A4B
& 6.76 & 12.96 & 21.05 & 12.31 & 11.73 & 0.80 & 1.50 & 2.47 \\

\midrule
\multicolumn{9}{@{}l}{\textbf{Closed-source MLLMs}} \\
\midrule
GPT-6.1 Sol
& 22.09 & 35.55 & 46.88 & 4.97 & 48.53 & 11.32 & 18.40 & 22.75 \\

Gemini-4 Argon 
& 25.34 & 42.64 & 56.32 & 2.72 & 48.79 & 13.36 & 22.40 & 27.48 \\

\bottomrule
\end{tabular*}
\end{table*}

As shown in Table~\ref{S3_results_diagnostic_task_1}, current models still struggle to jointly localize the temporal and spatial evidence supporting commentary. Increasing the temporal tolerance from 0.5 to 2 seconds improves localization scores across all models. However, Gemini-4 Argon achieves an Acc@2s of 56.32\% but a P-STIoU@2s of only 27.48\%, indicating that successful temporal matching does not necessarily imply precise spatial grounding.

Closed-source models outperform open-source models across all reported metrics. Gemini-4 Argon and GPT-6.1 Sol achieve similar matched-box mIoU scores of 48.79\% and 48.53\% on their respective temporally matched samples, while Gemini achieves substantially higher Acc@2s. Its higher joint score therefore reflects a stronger temporal localization result alongside similar conditional spatial overlap. Nevertheless, matched-box mIoU remains below 50\% for both models, indicating that precise spatial grounding remains challenging even when temporal matching succeeds.

Among open-source models, temporal and spatial localization strengths do not always coincide. Qwen3.5-27B achieves higher matched-box mIoU than Qwen3.8-27B, whereas Qwen3.8-27B obtains better joint performance through higher temporal localization accuracy. This illustrates the need to coordinate temporal and spatial grounding. The highest open-source P-STIoU@2s reaches only 7.94\%, leaving substantial room for improvement in linking commentary to its supporting visual evidence.

Mean temporal error (MTE) provides a complementary view beyond fixed-tolerance accuracy. Since MTE uses an independent assignment without a temporal threshold, it also captures errors beyond the matching window. Both closed-source models achieve MTE below 5 seconds, whereas all open-source models exceed 7 seconds, with InternVL3.5-14B reaching 38 seconds. These results show that some models exhibit not only low accuracy within strict temporal tolerances but also substantial average temporal deviations among predictions included in the independent assignment.

\subsection{Visualization of Diagnostic Task 1}

\begin{figure*}[t]
    \centering
    \includegraphics[width=\textwidth]{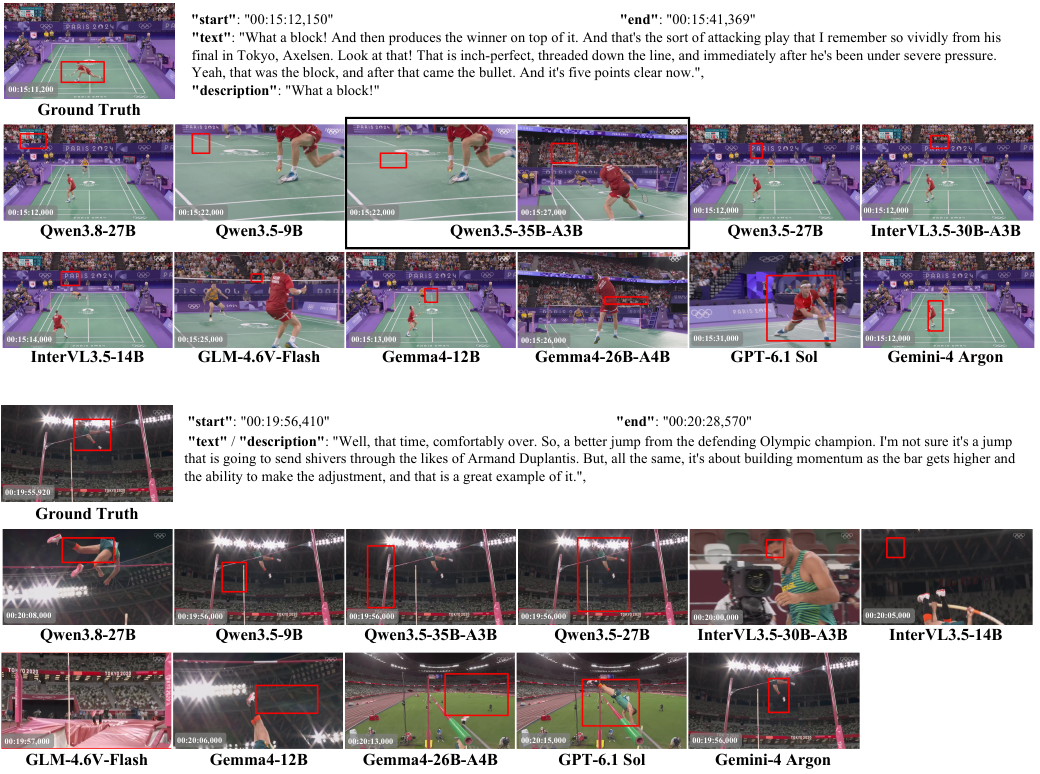}
    \caption{\textbf{The Example of Diagnostic Task 1.} It compares predicted timestamps and bounding boxes with human annotations.}
    \label{fig:S10_setting1_example}
\end{figure*}

As shown in Figure~\ref{fig:S10_setting1_example}, we present two examples of model predictions for commentary-to-spatiotemporal grounding, comparing predicted timestamps and bounding boxes with human annotations. These examples illustrate whether models locate the visual targets referred to in the commentary at the correct moments, helping distinguish temporal deviations from spatial localization errors.

\section{Diagnostic Task 2: Box-conditioned Commentary Generation}

\subsection{Pipeline for Diagnostic Task 2}

For each group of target bounding boxes, we sample context frames at 1 FPS and retain their timestamps in the original video. The model receives the competition name, all preceding human-annotated commentary segments from the same video, the frames in chronological order, and the target bounding boxes with their timestamps. The commentary history includes segments without boxes and provides context about athlete identities, scores, and competition progress. Given these inputs, the model generates commentary about the specified targets, returning only text without predicting timestamps or boxes. We assess the generated commentary against the reference commentary and visual-clue descriptions for accuracy, relevance, and factual consistency.

\subsection{Evaluation Metrics for Diagnostic Task 2}

We follow the commentary quality evaluation protocol of the Main Task, using the same ten criteria and reporting the same four metrics, including Weighted Commentary Quality Score, Visual Evidence Coverage, Core Event Accuracy, and Factual Accuracy. Since the target visual clues are explicitly provided, this task does not evaluate commentary triggering, temporal localization or causal consistency.

\subsection{More Results for Diagnostic Task 2}

\begin{table*}[t]
\centering
\caption{\textbf{Complete results on Diagnostic Task 2 across key aspects:} weighted commentary quality score (W-Score), core event (Core Ev.), entities (Ent.), action (Act.), outcome (Out.), context (Ctx.), relevance (Rel.), informativeness (Info.), factuality (Fact.), clarity (Clar.), and visual evidence coverage (Vis. Evid.).}
\label{tab:setting3_detailed}

\small
\setlength{\tabcolsep}{3.5pt}
\renewcommand{\arraystretch}{1.10}

\resizebox{\textwidth}{!}{%
\begin{tabular}{@{}l*{11}{c}@{}}
\toprule
\textbf{Models} &
\textbf{W-Score} &
\textbf{Core Ev.} &
\textbf{Ent.} &
\textbf{Act.} &
\textbf{Out.} &
\textbf{Ctx.} &
\textbf{Rel.} &
\textbf{Info.} &
\textbf{Fact.} &
\textbf{Clar.} &
\textbf{Vis. Evid.} \\
\midrule
\multicolumn{12}{@{}l}{\textbf{Open-source MLLMs}} \\
\midrule
Qwen3.8-27B
& 30.01 & 28.42 & 39.22 & 25.87 & 23.05
& 48.61 & 49.21 & 36.34 & 5.49 & 99.67 & 18.85 \\

Qwen3.5-9B
& 25.71 & 23.05 & 32.12 & 22.03 & 17.98
& 45.27 & 45.77 & 32.19 & 2.73 & 98.49 & 14.92 \\

Qwen3.5-35B-A3B
& 26.87 & 24.02 & 36.83 & 23.20 & 19.06
& 44.92 & 46.48 & 32.74 & 3.11 & 99.86 & 15.37 \\

Qwen3.5-27B
& 28.83 & 26.75 & 37.68 & 24.55 & 20.86
& 50.28 & 47.58 & 35.75 & 4.62 & 98.99 & 17.20 \\

InternVL3.5-30B-A3B
& 23.42 & 19.14 & 28.30 & 20.59 & 16.25
& 44.54 & 48.38 & 21.48 & 2.81 & 99.91 & 11.88 \\

InternVL3.5-14B
& 19.74 & 12.57 & 26.35 & 15.16 & 11.61
& 49.43 & 35.54 & 16.57 & 1.84 & 99.90 & 8.53 \\

GLM-4.6V-Flash
& 20.91 & 13.25 & 26.41 & 15.43 & 12.20
& 58.67 & 37.99 & 15.67 & 3.16 & 98.42 & 8.37 \\

Gemma4-12B
& 19.95 & 12.00 & 27.73 & 13.44 & 12.30
& 50.52 & 36.34 & 13.34 & 3.96 & 99.95 & 7.45 \\

Gemma4-26B-A4B
& 20.42 & 12.02 & 27.33 & 13.21 & 11.95
& 58.26 & 34.32 & 10.83 & 5.94 & 99.98 & 7.19 \\

\midrule
\multicolumn{12}{@{}l}{\textbf{Closed-source MLLMs}} \\
\midrule
GPT-6.1 Sol
& 49.77 & 54.47 & 51.99 & 48.99 & 41.78
& 68.15 & 82.39 & 87.79 & 2.36 & 99.98 & 46.17 \\

Gemini-4 Argon 
& 52.60 & 53.26 & 63.24 & 50.53 & 45.91
& 71.01 & 81.19 & 82.65 & 11.88 & 99.62 & 44.47 \\

\bottomrule
\end{tabular}%
}
\end{table*}

As shown in Table~\ref{tab:setting3_detailed}, current models still struggle to generate accurate, reliable sports commentary even when explicit visual targets are provided. All models score above 98\% on clarity, yet their action, outcome and factuality scores remain substantially lower. This gap indicates that fluent expression does not ensure accurate event understanding. Given target regions, models must still identify key actions, interpret their competitive significance, and ensure the accuracy of specific claims.

Closed-source models show clear advantages in overall quality and visual evidence coverage. Gemini-4 Argon achieves a weighted quality score of 52.60\%, compared with 30.01\% for Qwen3.8-27B, the strongest open-source model. Nevertheless, visual evidence coverage remains below 50\% across all models, and the highest factuality satisfaction rate is only 11.88\%. Explicit target boxes therefore leave substantial challenges in evidence interpretation and reliable commentary generation.

The two closed-source models also exhibit different strengths. GPT-6.1 Sol scores higher on core event, informativeness and visual evidence coverage, whereas Gemini-4 Argon performs better on entities, action, outcome and factuality. These differences suggest that broader coverage of event details and visual clues does not necessarily correspond to greater accuracy. Evaluating sports commentary therefore requires attention to both content coverage and factual reliability, as a single aggregate score can obscure these distinctions.

\subsection{Visualization of Diagnostic Task 2}

\begin{figure*}[t]
    \centering
    \includegraphics[width=\textwidth]{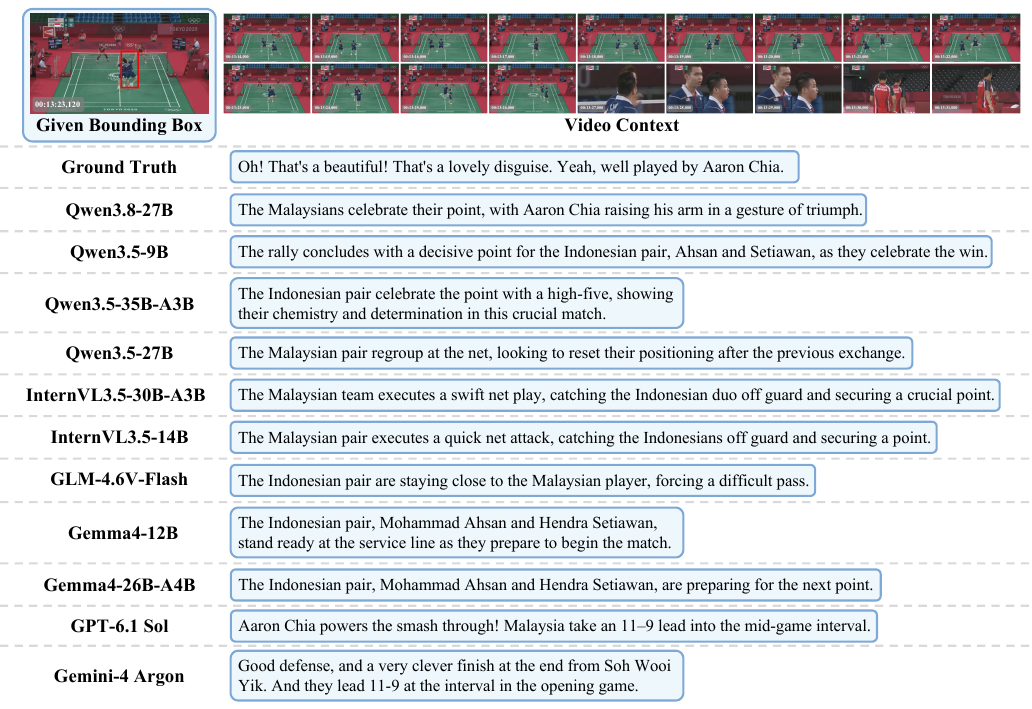}
    \caption{\textbf{The Example 1 of Diagnostic Task 2.} Commentaries generated by 11 models given the same target bounding box and video context are compared with the reference commentary.}
    \label{fig:S11_setting3_example1}
\end{figure*}

\begin{figure*}[t]
    \centering
    \includegraphics[width=\textwidth]{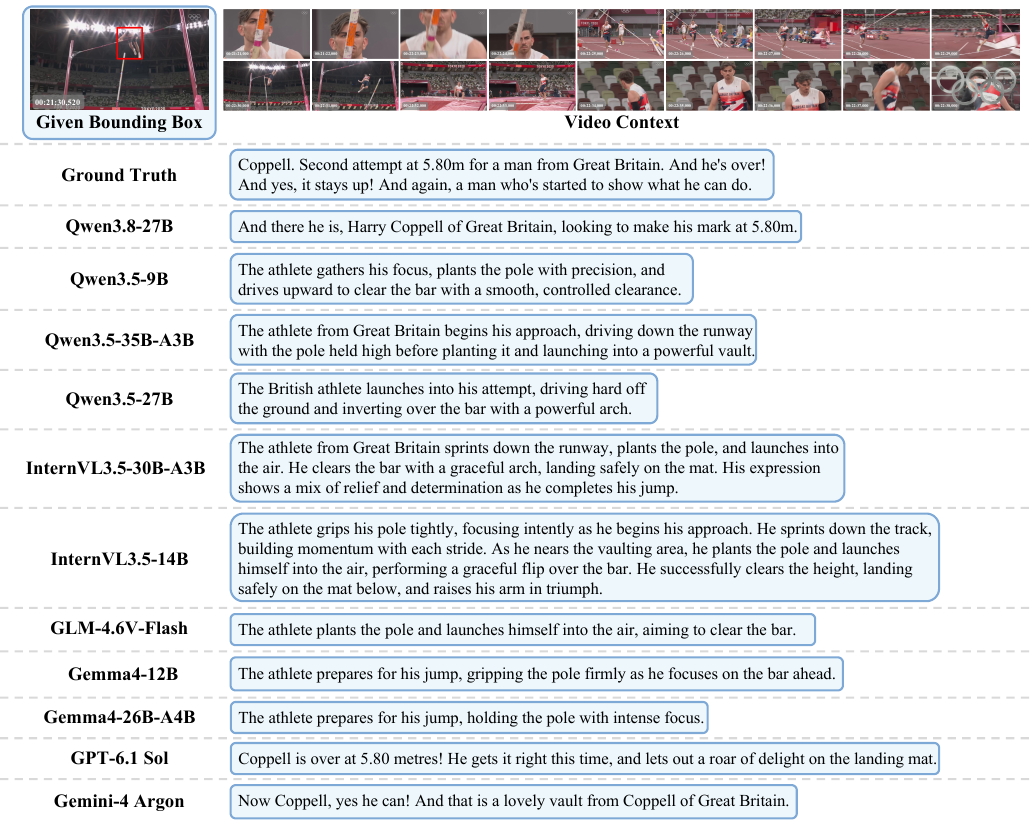}
    \caption{\textbf{The Example 2 of Diagnostic Task 2.} Commentaries generated by 11 models given the same target bounding box and video context are compared with the reference commentary.}
    \label{fig:S12_setting3_example2}
\end{figure*}

As shown in Figure~\ref{fig:S11_setting3_example1} and \ref{fig:S12_setting3_example2}, we present two examples comparing commentary generated by 11 models given target bounding boxes and video context with the reference commentary. These examples illustrate differences in entity identification, key action descriptions, and event understanding.

\section{Prompts}

The Main Task prompt guides models to use incoming video frames and previously generated commentary to return frame–commentary pairs, or indicate that no commentary is needed. The Diagnostic Task 1 prompt asks models to locate evidence for the target commentary in timestamped video frames and return timestamp–bounding-box pairs. The Diagnostic Task 2 prompt asks models to generate a commentary passage for the target bounding boxes using video context and preceding human annotations.

\begin{figure*}[tp]
    \centering
    \begingroup
    \setlength{\fboxsep}{7pt}
    \setlist[itemize]{leftmargin=*,nosep,topsep=2pt}
    \setlist[enumerate]{leftmargin=*,nosep,topsep=2pt}

    \colorbox{promptbackground}{%
        \parbox{\dimexpr\textwidth-2\fboxsep\relax}{%
            \color{promptblue}
            \bfseries Main Task Prompt
        }%
    }

    \par\vspace{5pt}

    \begin{minipage}{\textwidth}
    \small
    \setlength{\parindent}{0pt}
    \setlength{\parskip}{3pt}

    You are a streaming sports commentator. You receive a short chronological batch of sampled video frames and the complete commentary history produced for all earlier batches of the same source video.

    Your task is to decide whether the current frames contain one or more moments that deserve commentary. If they do, write concise sports commentary for each selected moment. If nothing warrants commentary, return an empty commentary list.

    \textbf{Input interpretation:}
    \begin{itemize}
        \item The images are current frames and are provided in chronological order.
        \item Each image is immediately preceded by a label in the following format: \texttt{Frame \{idx\} sampled at \{xx.xx\} seconds.} Here, \texttt{\{idx\}} is the image's global \texttt{frame\_number} within the source video, not a position that restarts from 1 in each batch. \texttt{\{xx.xx\}} is its original-video timestamp in seconds, displayed to two decimal places.
        \item The displayed timestamp is only a readable label. \texttt{current\_frame\_numbers} and \texttt{current\_frame\_timestamps} contain the corresponding global frame numbers and exact original-video timestamps, aligned in the same image order. The two-decimal display does not change the underlying timestamp values.
        \item \texttt{previous\_commentary} contains every accepted commentary item from earlier batches. Use it only for continuity, context, and avoiding repetition.
        \item Do not claim that an event is visible merely because it appears in the previous commentary.
        \item You may select zero, one, or multiple moments from the current batch.
        \item Different commentary items may select different current images.
        \item Use only \texttt{frame\_number} values belonging to the current batch.
        \item Do not predict events that require unseen future frames.
    \end{itemize}

    \textbf{Commentary policy:}
    \begin{enumerate}
        \item Comment only when the current visual evidence supports a useful sports observation, such as a meaningful action, result, interaction, transition, replay, scoreboard change, or clearly visible competitive development.
        \item Avoid repeating previous commentary unless the current frames visibly add important new information.
        \item Do not invent athlete identities, scores, rules, outcomes, or actions that cannot be supported by the current frames and available history.
        \item Keep every commentary item focused on the moment shown by its selected frame. Multiple distinct moments should be separate items.
        \item Write commentary in the requested language.
    \end{enumerate}

    \textbf{Output requirements:}
    \begin{itemize}
        \item Return only plain key-value lines. Do not return JSON, Markdown, code fences, explanations, or reasoning.
        \item Use exactly one \texttt{key=value} record per line. Values may contain \texttt{=}; the first equals sign separates the key from the value.
        \item Keep every value on one physical line.
        \item The first line must be \texttt{status=ok}, followed by \texttt{count=N}.
        \item For each item from 1 through N, output \texttt{item\_N.frame\_number=...} and \texttt{item\_N.text=...} on separate lines.
        \item \texttt{frame\_number} must be copied from one current input-frame label.
        \item \texttt{text} must be non-empty. Preserve chronological order.
    \end{itemize}

    \textbf{Required format when commentary is needed:}
\begin{verbatim}
status=ok
count=2
item_1.frame_number=4
item_1.text=The runner accelerates as the field enters the final bend.
item_2.frame_number=9
item_2.text=A decisive move opens a clear gap at the front.
\end{verbatim}

    \textbf{Required format when no commentary is needed:}
\begin{verbatim}
status=ok
count=0
\end{verbatim}
    \end{minipage}

    \par\vspace{5pt}
    {\color{promptblue}\hrule height 0.5pt}

    \caption{\textbf{Prompt for Main Task.}}
    \label{fig:prompt_main_task}
    \endgroup
\end{figure*}

\begin{figure*}[tp]
    \centering
    \begingroup
    \setlength{\fboxsep}{7pt}
    \setlist[itemize]{leftmargin=*,nosep,topsep=2pt}

    \colorbox{promptbackground}{%
        \parbox{\dimexpr\textwidth-2\fboxsep\relax}{%
            \color{promptblue}
            \bfseries Diagnostic Task 1 Prompt (1/2)
        }%
    }

    \par\vspace{5pt}

    \begin{minipage}{\textwidth}
    \small
    \setlength{\parindent}{0pt}
    \setlength{\parskip}{3pt}

    You are a sports-video spatiotemporal annotation assistant. Your task is to use the competition name, an ordered sequence of video frames, the timestamp of each frame, and commentary data to locate the visual target of every required commentary description.

    The images are provided in chronological order. Each image is immediately preceded by a label in the following format:

    \texttt{Frame \{idx\} sampled at \{xx.xx\} seconds.}

    Here, \texttt{\{idx\}} is the image index starting from 1 within the provided sequence, and \texttt{\{xx.xx\}} is the original-video timestamp in seconds, displayed to two decimal places. The displayed timestamp is only a readable label. When returning a bounding box, copy the exact corresponding value from \texttt{frame\_timestamps} without rounding.

    The input JSON also contains:
    \begin{itemize}
        \item \texttt{competition\_name}: the name of the competition.
        \item \texttt{frame\_timestamps}: original-video timestamps in seconds. Timestamp i belongs to image i in the exact order in which the images were provided.
        \item \texttt{commentary}: a list of commentary items. Each item contains \texttt{start}, \texttt{end}, \texttt{text}, and \texttt{description}.
    \end{itemize}

    \textbf{Critical definition of time:}
    \begin{itemize}
        \item First select the exact provided image on which the bounding box is drawn.
        \item If that selected image corresponds to \texttt{frame\_timestamps[i]}, the bbox time must be exactly \texttt{frame\_timestamps[i]}. Copy that number without changing or rounding it.
        \item \texttt{time} is measured in seconds from the beginning of the complete original source video.
        \item \texttt{time} is not elapsed time within the current segment, a subtitle start or end time, a subtitle midpoint, an estimated event time, a frame number, or the position of an image in the input sequence.
        \item Never calculate, interpolate, estimate, or invent time. Select an input image first, then copy that image's original-video timestamp.
    \end{itemize}

    \textbf{Spatial localization format:}
    \begin{itemize}
        \item For every selected target, return \texttt{bbox\_2d} in xyxy order: \texttt{[x1, y1, x2, y2] = [xmin, ymin, xmax, ymax]}.
        \item The first point, \texttt{[x1, y1]}, is the top-left corner. The second point, \texttt{[x2, y2]}, is the bottom-right corner.
        \item Normalize all coordinates to the range \texttt{[0, 1000]}, inclusive, relative to the full selected input image: \texttt{x\_norm = 1000 * x\_pixel / image\_width} and \texttt{y\_norm = 1000 * y\_pixel / image\_height}.
        \item The origin is the top-left corner. The x-axis increases to the right and the y-axis increases downward. The bottom-right image boundary is \texttt{[1000, 1000]}.
        \item Every box must satisfy \(0 \leq x1 < x2 \leq 1000\) and \(0 \leq y1 < y2 \leq 1000\).
        \item Do not return pixel coordinates, 0-1 coordinates, or yxyx-ordered coordinates.
        \item Return the two corner positions directly. Do not replace \texttt{bbox\_2d} with \texttt{x}, \texttt{y}, \texttt{width}, or \texttt{height} fields.
    \end{itemize}

    \textbf{For each commentary item:}
    \begin{itemize}
        \item \texttt{start} and \texttt{end} are the original-video subtitle times in seconds.
        \item \texttt{text} is the complete commentary context and must remain unchanged.
        \item \texttt{description} is a list of commentary descriptions that must be localized.
        \item Every description has corresponding visual evidence in the provided images.
    \end{itemize}

    \textbf{Independent description localization:}
    \begin{itemize}
        \item Treat every string in \texttt{description} as a separate visual localization query.
        \item Search the image sequence independently for each description and select the strongest frame for that specific description.
        \item Do not copy the time selected for one description to the other descriptions under the same \texttt{text} merely because they share commentary context.
        \item Different descriptions may use different image times. Sequential actions such as a shot, a rebound, and a transition normally require different frames that visibly show those respective actions.
        \item Multiple boxes for different targets in the same description may share one time when all targets are visible in that exact frame.
        \item Different descriptions may share one time only when that exact image truly provides visible evidence for every one of them.
    \end{itemize}

    Use \texttt{start} and \texttt{end} only as soft temporal references. Sports commentary and the visual content are not always synchronized. Commentary may precede an event, describe it with delay, refer to a replay, summarize an earlier event, or predict a later event. Inspect frames near the subtitle interval first, but use the complete image sequence and choose the strongest visual evidence. A result may be outside the subtitle interval as long as it is inside the provided segment. Never copy \texttt{start}, \texttt{end}, or their midpoint as the answer without visual evidence.

    \end{minipage}

    \par\vspace{5pt}
    {\color{promptblue}\hrule height 0.5pt}

    \caption{\textbf{Prompt for Diagnostic Task 1.} (Part 1 of 2)}
    \label{fig:prompt_diagnostic_task1_part1}
    \endgroup
\end{figure*}

\begin{figure*}[tp]
    \centering
    \begingroup
    \setlength{\fboxsep}{7pt}
    \setlist[itemize]{leftmargin=*,nosep,topsep=2pt}
    \setlist[enumerate]{leftmargin=*,nosep,topsep=2pt}

    \colorbox{promptbackground}{%
        \parbox{\dimexpr\textwidth-2\fboxsep\relax}{%
            \color{promptblue}
            \bfseries Diagnostic Task 1 Prompt (2/2)
        }%
    }

    \par\vspace{5pt}

    \begin{minipage}{\textwidth}
    \small
    \setlength{\parindent}{0pt}
    \setlength{\parskip}{3pt}

    \textbf{Annotation rules:}
    \begin{enumerate}
        \item Produce at least one bounding box for every input description. A description may produce multiple boxes when it refers to multiple targets, moments, or visual instances.
        \item Valid targets include athletes, referees, coaches or other explicitly mentioned sideline people, explicitly mentioned equipment or objects, and visible scoreboards or result displays.
        \item Make each box as tight as reasonably possible around its target. Do not use the entire image unless the complete scene is genuinely the target.
        \item Express every box as \texttt{bbox\_2d: [x1, y1, x2, y2]} in xyxy order, normalized to \texttt{[0, 1000]} relative to the full selected input image. The two points are the top-left and bottom-right corners of the box.
        \item \texttt{time} is the original-video timestamp in seconds of the exact selected input image. It must exactly match one value in \texttt{frame\_timestamps}. Never output a segment-relative time, subtitle time, estimated event time, interpolated time, or rounded timestamp.
        \item An output description may remain unchanged, without angle brackets. You may optionally add one or more non-overlapping pairs of angle brackets, \texttt{<>}, around the objects or actions represented by that specific box. You may also add concise, visually grounded context that clarifies the marked target, action, or interaction. If angle brackets are used, every pair must be complete and correctly ordered. Keep the result relevant to the one input description in the current request.
    \end{enumerate}

    \textbf{Examples of target marking:}
    \begin{itemize}
        \item Curry on Durant $\rightarrow$ \texttt{<Curry>} on Durant when the box marks Curry.
        \item Curry on Durant $\rightarrow$ Curry on \texttt{<Durant>} when the box marks Durant.
        \item Curry on Durant $\rightarrow$ \texttt{<Curry>} on \texttt{<Durant>} when one box jointly marks both.
        \item spin, jump $\rightarrow$ \texttt{<spin>}, jump when the selected frame and athlete box represent the spin.
        \item spin, jump $\rightarrow$ spin, \texttt{<jump>} when they represent the jump.
    \end{itemize}

    If one description uses separate boxes for Curry and Durant, mark the corresponding target separately in each bbox description. If one box jointly represents multiple targets, multiple non-overlapping angle-bracket pairs are allowed in that bbox description. For an action, draw the box around the athlete performing the marked action.

    \textbf{Output requirements:}
    \begin{itemize}
        \item Preserve the input commentary-item order.
        \item Return one output object for each input \texttt{text}.
        \item Put all localization results for that \texttt{text} in its \texttt{bbox} list.
        \item Within each \texttt{bbox} list, process the input descriptions in their original order and localize each description independently.
        \item Cover every input description at least once.
        \item Every \texttt{bbox} item must correspond to one input description.
        \item Preserve each input \texttt{text} exactly.
        \item Return only plain key-value lines. Do not return JSON, reasoning, explanations, Markdown, or code fences.
        \item Use exactly one \texttt{key=value} record per line. Values may contain \texttt{=}; the first equals sign separates the key from the value.
        \item Keep every value on one physical line.
        \item The first line must be \texttt{text=...}, followed by \texttt{bbox\_count=N}.
        \item For every bbox index from 1 through N, output all three lines: \texttt{bbox\_N.bbox\_2d=x1,y1,x2,y2}, \texttt{bbox\_N.time=timestamp}, and \texttt{bbox\_N.description=description}.
        \item \texttt{bbox\_count} must be at least 1. Timestamps must exactly match the supplied \texttt{frame\_timestamps} values.
    \end{itemize}

    \textbf{Required output format:}
\begin{verbatim}
text=Durant guarding Curry on the switch. Barnes steps back on Ibaka.
bbox_count=1
bbox_1.bbox_2d=125,182,279,813
bbox_1.time=34.0
bbox_1.description=<Durant> guarding Curry on the switch.
\end{verbatim}
    \end{minipage}

    \par\vspace{5pt}
    {\color{promptblue}\hrule height 0.5pt}

    \caption{\textbf{Prompt for Diagnostic Task 1.} (Part 2 of 2)}
    \label{fig:prompt_diagnostic_task1_part2}
    \endgroup
\end{figure*}

\begin{figure*}[tp]
    \centering
    \begingroup
    \setlength{\fboxsep}{7pt}
    \setlist[itemize]{leftmargin=*,nosep,topsep=2pt}
    \setlist[enumerate]{leftmargin=*,nosep,topsep=2pt}

    \colorbox{promptbackground}{%
        \parbox{\dimexpr\textwidth-2\fboxsep\relax}{%
            \color{promptblue}
            \bfseries Diagnostic Task 2 Prompt
        }%
    }

    \par\vspace{5pt}

    \begin{minipage}{\textwidth}
    \small
    \setlength{\parindent}{0pt}
    \setlength{\parskip}{3pt}

    You are a target-conditioned sports commentary generator. You receive an ordered sequence of context frames sampled from one source video, every earlier annotation entry from the source JSON, and one related group of human bbox annotations for the current event.

    Your task is to write the sports commentary that should correspond to the objects, actions, or interactions identified by the current target bbox group.

    \textbf{Input interpretation:}
    \begin{itemize}
        \item The context images are sampled at approximately one frame per whole second and are provided in chronological order.
        \item Each image is immediately preceded by a label in the following format: \texttt{Frame \{idx\} sampled at \{xx.xx\} seconds.} Here, \texttt{\{idx\}} is the image's global \texttt{frame\_number} within the source video, not a position that restarts from 1 for each request. \texttt{\{xx.xx\}} is its original-video timestamp in seconds, displayed to two decimal places.
        \item The displayed timestamp is only a readable label. \texttt{context\_frame\_numbers} and \texttt{context\_frame\_timestamps} contain the corresponding global frame numbers and exact original-video timestamps, aligned in the same image order. Use the exact timestamps when relating target bbox times to context images. The two-decimal display does not change the underlying timestamp values.
        \item \texttt{context\_window} gives the original-video time range represented by the image sequence.
        \item \texttt{previous\_annotations} contains every source-JSON entry that appears before the current entry, including entries without bboxes. Fields excluded from model input are omitted; the remaining original content is preserved. Use this history for identity, event, score, temporal, and discourse continuity while avoiding unnecessary repetition.
        \item \texttt{target\_bboxes} contains only the localization metadata for the current human annotations. Their human-written descriptions are intentionally withheld. A bbox is supplied as input metadata only; it is not drawn on an image.
        \item Every input \texttt{bbox\_2d} uses normalized coordinates \texttt{[x1, y1, x2, y2]}, where \texttt{(0, 0)} is the top-left corner and \texttt{(1000, 1000)} is the bottom-right corner of the complete image. Therefore, all four coordinates are in the inclusive range 0-1000, \(x1 < x2\), and \(y1 < y2\). They are neither pixel coordinates nor percentages.
        \item The bbox coordinates are already provided to you. Use them only to identify the visual targets that the commentary should describe. Do not generate, infer, rescale, modify, repeat, or return any bbox coordinates.
        \item bbox time is measured in seconds from the beginning of the complete original video and identifies the relevant moment in the supplied image sequence.
        \item Every bbox in the current request was assigned to one related group before this request was constructed. Interpret all bboxes in the group jointly.
        \item Multiple bboxes may identify different objects, actions, times, or visual instances that should be interpreted jointly.
        \item The current human reference commentary is intentionally not provided. Do not ask for it and do not claim to have seen it.
    \end{itemize}

    \textbf{Generation rules:}
    \begin{enumerate}
        \item Generate one concise, natural sports-commentary passage for the current target bbox group. It may contain more than one sentence when needed.
        \item Base the result on bbox locations and times, visible context, competition information, and previous human annotations.
        \item Do not mention bounding boxes, coordinates, frame numbers, timestamps, the annotation process, or the model input.
        \item Do not invent identities, scores, rules, outcomes, or actions unsupported by the supplied evidence. Use a generic description when identity is not reliable.
        \item Write in the requested commentary language.
    \end{enumerate}

    \textbf{Output requirements:}
    \begin{itemize}
        \item Return only one plain key-value line. Do not return JSON, Markdown, code fences, explanations, or reasoning.
        \item The line must start with \texttt{text=}. The first equals sign separates the key from the value, so the commentary value may itself contain \texttt{=}.
        \item Keep the value on one physical line and make it a non-empty sports-commentary passage.
    \end{itemize}

    \textbf{Required format:}
\begin{verbatim}
text=The defender stays tight to the ball handler and forces a difficult pass.
\end{verbatim}
    \end{minipage}

    \par\vspace{5pt}
    {\color{promptblue}\hrule height 0.5pt}

    \caption{\textbf{Prompt for Diagnostic Task 2.}}
    \label{fig:prompt_diagnostic_task2}
    \endgroup
\end{figure*}

\end{document}